\documentclass[10pt,letterpaper]{article}
\usepackage{mvplab}

\usepackage{array}
\usepackage{bm}
\usepackage{listings}
\usepackage{multirow}
\usepackage{placeins}
\usepackage{pifont}

\definecolor{hirow}{HTML}{F8D7DA}    
\definecolor{hicell}{HTML}{FFF3CD}   
\definecolor{best}{HTML}{FDEDEE}     

\newcommand{\bestnum}[1]{\cellcolor{best}\bfseries #1}
\newcommand{\second}[1]{\cellcolor{hicell}#1}
\definecolor{thirdcell}{RGB}{225,238,248}
\newcommand{\thirdnum}[1]{\cellcolor{thirdcell}{#1}}

\title{Stereo Geometry Transformer}
\shorttitle{Stereo Geometry Transformer} 

\author{%
  Junpeng~Jing\affilmark{1} \and
  Yihan~Wang\affilmark{2} \and
  Zhelun~Shen\affilmark{1} \and
  Rolandos~Alexandros~Potamias\affilmark{1} \\
  Stefanos~Zafeiriou\affilmark{1} \and
  Jiankang~Deng\affilmark{1}\corresponding}
\affiliation{\affilmark{1}MVP Lab \& Imperial College London \qquad \affilmark{2}Princeton University}
\mvpdate{\today}
\projecturl{https://tomtomtommi.github.io/SGT}
\githuburl{https://github.com/TomTomTommi/SGT}
\correspondence{Jiankang Deng}{j.deng16@imperial.ac.uk}

\begin{document}

\begin{abstract}
We present Stereo Geometry Transformer (SGT), a large
transformer for full-resolution stereo matching with
strong zero-shot generalization.
Despite the success of transformers in 3D vision,
effective model scaling for full-resolution stereo
matching remains challenging.
SGT retains simple geometric guidance and uses standard
vision transformer architectures for disparity initialization
and iterative refinement, maintaining dense features,
recurrent states, and disparity predictions at full
image resolution.
Our analysis identifies refinement as a key performance
bottleneck and guides the development of an effective
scaling strategy.
Naively increasing model capacity, however, can
destabilize training.
We therefore introduce a simplified mixture-of-Laplace
loss that improves the conditioning of uncertainty
prediction, stabilizing optimization and enabling
more effective model scaling.
Extensive experiments demonstrate state-of-the-art
results in both zero-shot and in-domain evaluations
on standard stereo benchmarks.
In particular, SGT reduces zero-shot Bad-1 error
by 42.3\% on the ETH3D test leaderboard relative to
the strongest compared baseline.
\end{abstract}
\maketitle
\suppressfloats[t]

\section{Introduction}
\label{sec:intro}

Stereo matching estimates dense correspondences between
rectified image pairs, enabling metric depth recovery
through camera calibration.
Deep learning has substantially advanced this task through
CNN-based feature extraction and cost-volume
aggregation~\cite{mayer2016large, chang2018pyramid, guo2019group},
with recurrent frameworks enabling progressive disparity
refinement~\cite{lipson2021raft, xu2023iterative}.
Many of these methods perform matching and refinement
at reduced spatial resolutions, followed by upsampling
to produce full-resolution predictions.
Preserving thin structures and sharp disparity boundaries
through this process remains challenging.

Meanwhile, transformers have demonstrated strong capabilities
in monocular depth estimation~\cite{yang2024depth, yang2024depth2}
and multi-view reconstruction~\cite{wang2025vggt, wang2026vggt},
highlighting their potential for learning geometric
representations at scale. Recent stereo methods have begun to explore this potential
through different architectural choices.
WAFT-Stereo~\cite{wang2026waft} establishes an effective
warping-based framework with transformers,
but its module remains at small scale
and operates at half image resolution.
NBS~\cite{taamazyan2026nbs} demonstrates the potential of
large general-purpose transformers for direct disparity
prediction, but does not explicitly encode the epipolar
constraint.
Their contrasting choices in model scale and geometric
priors motivate us to explore model scaling while
retaining the minimal geometric guidance of stereo matching.

To this end, we first build a full-resolution baseline
based on~\cite{wang2026waft}, with initial
disparity classification followed by warping-based
iterative refinement.
Within this framework, we examine where additional
capacity is most beneficial.
It is observed that finer disparity classification substantially improves
initialization without improving the final predictions,
suggesting a bottleneck in the following refinement.
Further comparisons show that finer tokenization does
not consistently improve accuracy, whereas larger
refinement models yield more reliable gains.
Realizing these gains, however, requires addressing
the training instability encountered when scaling with
the existing Mixture-of-Laplace (MoL)
objective~\cite{wang2024sea}.
We therefore introduce Simplified Mixture-of-Laplace
(SMoL), which normalizes the uncertainty head's input
and simplifies its output parameterization while
preserving the underlying mixture likelihood.
These changes reduce sensitivity to feature magnitudes
and remove redundant degrees of freedom, improving
the conditioning of uncertainty prediction.
This stabilizes optimization and enables more effective
scaling of the model.

\begin{figure}[tbp]
\centering
\includegraphics[width=\linewidth]{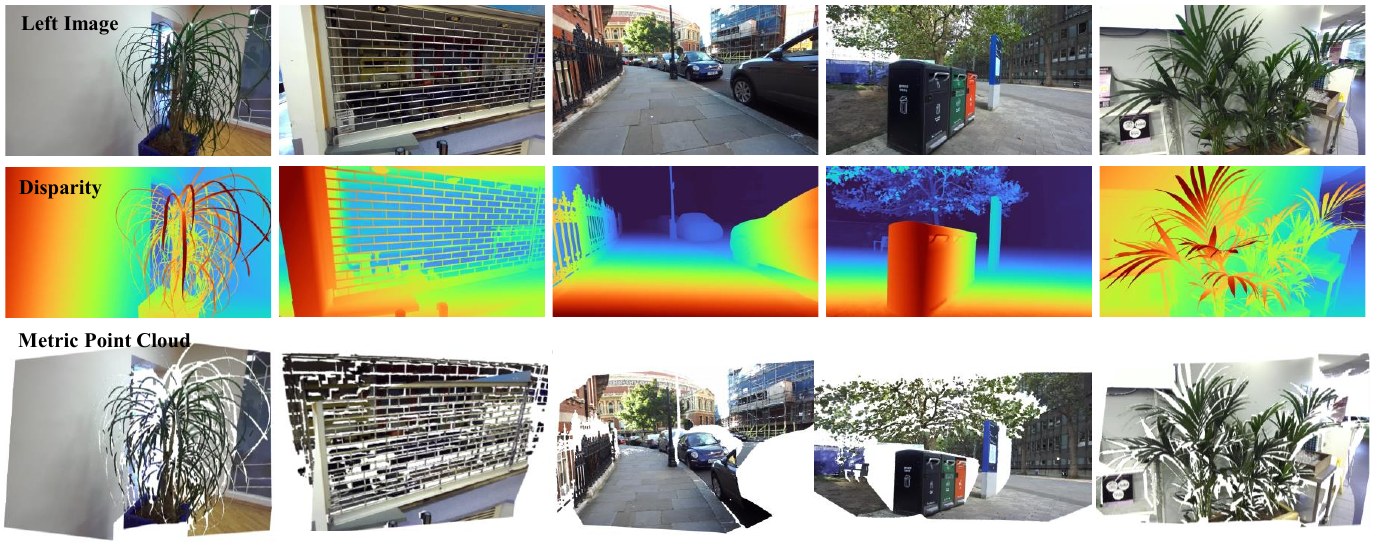}
\caption{Zero-shot stereo reconstruction in real-world scenes.
SGT generalizes to indoor and outdoor environments,
recovering fine structures such as plant leaves and metal
grilles alongside the overall scene geometry.
From top to bottom: input left images, predicted disparity
maps, and metric point clouds reconstructed using camera
calibration.}
\label{fig:figure1}
\end{figure}

\begin{figure}[tbp]
\centering
\includegraphics[width=.66\linewidth]{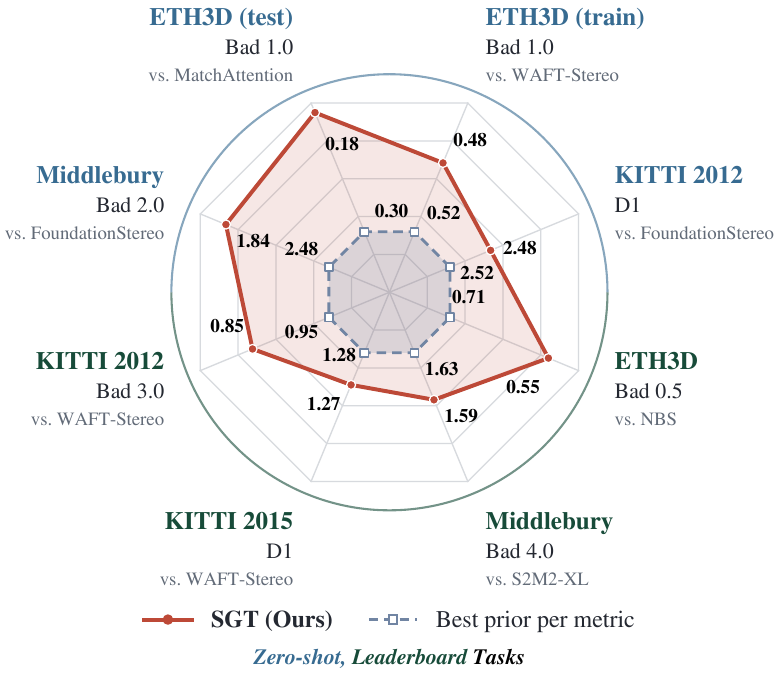}
\caption{Zero-shot (blue) and leaderboard (green) performance on commonly used real-world stereo benchmarks. Each axis compares SGT with the best baseline among
the compared methods.}
\label{fig:figure2}
\end{figure}

Building on these architectural and optimization
choices, we present Stereo Geometry Transformer
(SGT), a large transformer for full-resolution stereo
matching.
The model uses standard vision transformers for disparity
initialization and iterative refinement, maintaining
dense matching features, recurrent states, and disparity
predictions at the input resolution.
As illustrated in Fig.~\ref{fig:figure1}, SGT preserves
fine geometric structures in diverse real-world scenes.
Extensive evaluations on standard real-world stereo
benchmarks~\cite{kitti12, kitti15, eth3d, middlebury}
demonstrate strong zero-shot generalization.
After benchmark-specific fine-tuning, SGT also achieves
state-of-the-art results on multiple benchmarks, with
representative comparisons summarized in
Fig.~\ref{fig:figure2}.

Our contributions are summarized as follows:
\begin{itemize}
    \item We present SGT, a large full-resolution stereo matching
    framework built around standard vision transformers,
    and identify an effective scaling strategy.

    \item We introduce SMoL, which stabilizes training
    and enables effective scaling of the framework.

    \item We demonstrate state-of-the-art results in
    both zero-shot and in-domain evaluations across
    standard benchmarks.
\end{itemize}

\section{Related Work}

In this section, we first review CNN-based methods, followed by a discussion of approaches using transformers.

\subsection{CNN-based Stereo Matching}

CNN-based stereo matching has traditionally relied on 3D or 4D cost volumes to represent correspondence evidence, followed by convolutional aggregation for disparity estimation~\cite{pang2017cascade, chang2018pyramid, liang2018learning, yang2019hierarchical, zhang2019ga, guo2019group, xu2020aanet, cheng2020hierarchical, gu2020cascade, guo2023openstereo, stereocarla}. Iterative approaches, exemplified by RAFT-Stereo~\cite{lipson2021raft}, progressively refine disparity estimates through recurrent updates guided by matching evidence and contextual features. Subsequent advances include adaptive group correlation~\cite{li2022practical}, geometry encoding volumes~\cite{xu2023iterative}, and adaptive frequency information selection~\cite{wang2024selective}, contributing to improved performance on standard benchmarks~\cite{middlebury, eth3d, kitti12, kitti15}. Related work extends stereo matching from image pairs to videos, incorporating temporal information to improve disparity consistency across frames~\cite{karaev2023dynamicstereo, jing2024matchstereovideos, jing2024matchstereovideosbidirectional, jing2025stereovideotemporallyconsistent}. Another line of research focuses on efficient architectures for practical deployment, targeting real-time inference and resource-constrained applications~\cite{duggal2019deeppruner, wang2020fadnet, bangunharcana2021correlate, xu2022acvnet, xu2023accurate, xu2021bilateral, tankovich2021hitnet, xu2025banet, jing2025liteanystereo, jing2026litestereov2}.

Beyond in-domain accuracy, recent research focuses
on zero-shot generalization, where a single checkpoint is
applied across unseen domains without fine-tuning.
Existing efforts pursue this goal through domain-invariant
representation learning~\cite{chuah2022itsa, zhang2022revisiting,
chang2023domain, rao2023masked} and robust network
components~\cite{shen2021cfnet, guo2024stereo, Jing_2023_ICCV}.
More recently, stereo methods leverage transferable
representations and geometric priors from monocular models~\cite{yang2024depth, yang2024depth2}
to improve zero-shot robustness~\cite{bartolomei2024stereo,
zhang2024learning, zhou2024all,
cheng2025monstermarrymonodepthstereo,
cheng2025monsterunifiedstereomatching,
jiang2025defomstereodepthfoundationmodel,
wen2025foundationstereozeroshotstereomatching}.
Nevertheless, these methods retain explicit cost volumes,
whose memory demands grow with resolution and
disparity search range.
This overhead confines matching
to reduced-resolution grids, typically at one quarter
of the input resolution.

\subsection{Transformer-based Stereo Matching}

Early transformer-based methods introduce attention to
capture long-range dependencies and facilitate cross-view
interaction~\cite{li2021revisiting, guo2022context,
su2022chitransformer, xu2023unifying, karaev2023dynamicstereo}.
Recent hybrid architectures combine convolutional features
with transformers:
S2M2~\cite{min2025s2m2} integrates CNN feature
pyramids with multi-resolution transformers, while
DepthFocus~\cite{min2026depthfocus} introduces
depth-conditioned feature modulation for controllable
depth estimation.
Other methods directly predict disparity using
general-purpose transformers.
CroCo~\cite{weinzaepfel2023croco} transfers representations
learned through cross-view completion pretraining,
while NBS~\cite{taamazyan2026nbs} combines local and
global self-attention with large-scale synthetic training.

WAFT-Stereo~\cite{wang2026waft} replaces cost volumes
with feature-space warping and uses transformer-based
iterative updates to incorporate global context.
Its refinement operates at half the input resolution,
with convex upsampling used to produce full-resolution
predictions.
Although this framework supports standard transformer
architectures, its updater remains at a small model scale.
Building on this formulation, we explore full-resolution
refinement and architectural and optimization choices
for effective model scaling.

\section{Method}

In this section, we first describe the SGT framework
(Sec.~\ref{sec: framework}), followed by the SMoL
objective (Sec.~\ref{sec: smol}) and training strategy
(Sec.~\ref{sec: training}).

\subsection{Framework} \label{sec: framework}
\begin{figure}[tbp]
\centering
\includegraphics[width=\linewidth]{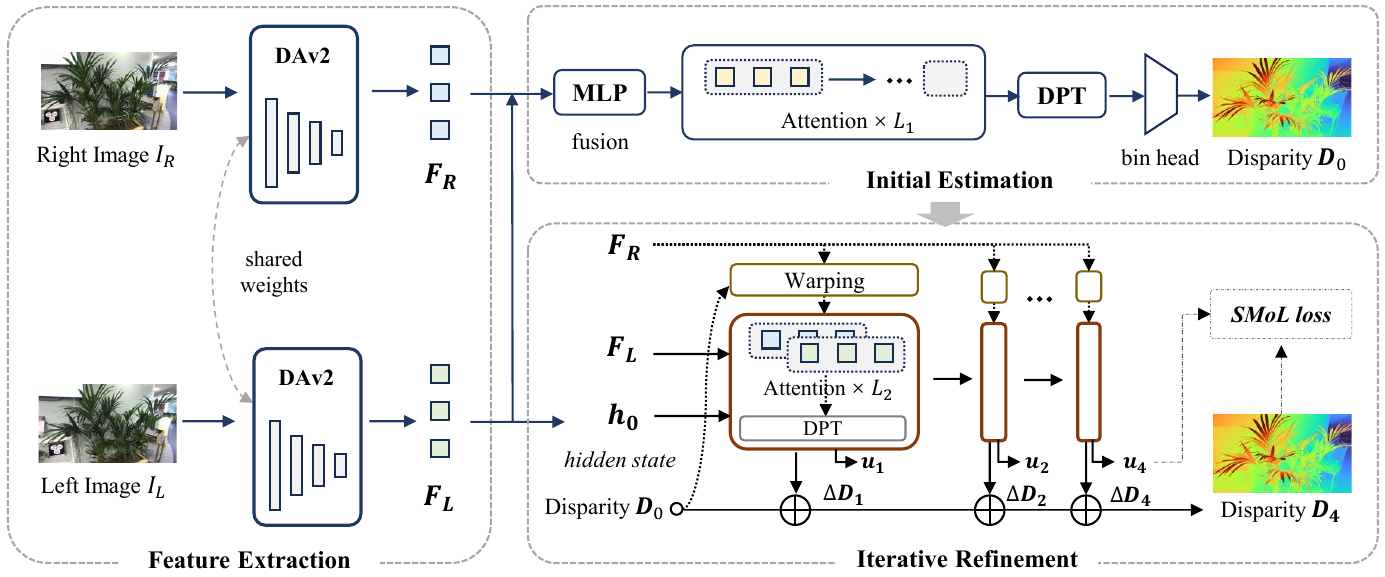}
\caption{Architecture overview of SGT.
A shared DAv2~\cite{yang2024depth2} encoder extracts stereo
features for initial disparity classification.
A transformer updater then performs four refinement iterations
using warped right-view features, with parameters shared
across iterations.
Matching features, recurrent states, and disparity predictions
are maintained at full resolution.
All refinement predictions are supervised by SMoL
(Sec.~\ref{sec: smol}) to stabilize training.}
\label{fig:framework}
\end{figure}

In Fig.~\ref{fig:framework}, SGT comprises
three stages: feature extraction, initial disparity
estimation, and iterative refinement.

\noindent \textbf{Feature Extraction.}
Given a rectified stereo pair
$\mathbf{I}_{L},\mathbf{I}_{R}
\in\mathbb{R}^{H\times W\times3}$,
SGT estimates a dense left-view disparity map
$\mathbf{D}\in\mathbb{R}^{H\times W\times1}$.
A shared image encoder initialized from
DAv2~\cite{yang2024depth2} processes the two views
independently.
Its intermediate features are decoded by a shared
DPT-style decoder into full-resolution matching features
$\mathbf{F}_{L},\mathbf{F}_{R}
\in\mathbb{R}^{H\times W\times C}$,
where $C$ denotes the feature dimension.
A separate decoding branch takes the channel-wise
concatenation of the corresponding encoder features
from both views and produces the initial recurrent state
$\mathbf{h}_{0}\in\mathbb{R}^{H\times W\times C}$.

\noindent \textbf{Initial Estimation.}
We adopt the classification-before-refinement paradigm
used in~\cite{wang2026waft}, but predict disparity at full image resolution.
The matching features $\mathbf{F}_{L}$ and $\mathbf{F}_{R}$
are concatenated along the channel dimension and fused
by a pointwise MLP.
The fused features are tokenized and processed by
$L_1$ transformer blocks.
A DPT decoder and a bin head predict a per-pixel
disparity distribution, whose expectation gives
$\mathbf{D}_{0}$.
Direct full-resolution prediction removes the need
for mask prediction and convex upsampling.

\begin{figure}[tbp]
\centering
\includegraphics[width=\linewidth]{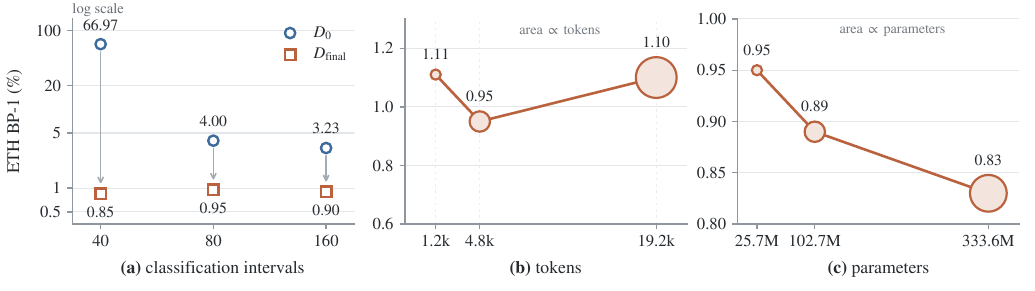}
\caption{Scaling analysis on ETH3D using a full-resolution
baseline built on \cite{wang2026waft}.
(a) Increasing the number of disparity intervals reduces
initialization error without improving final accuracy,
suggesting a bottleneck in refinement.
(b) Increasing token count does not consistently reduce
final error, whereas (c) larger refinement transformers
yield progressively lower final error.
Errors are Bad 1.0 over all valid pixels.}
\label{fig:scaling}
\end{figure}

In its ablation of classification granularity,
WAFT-Stereo~\cite{wang2026waft} reports only final
prediction accuracy.
Our analysis of $\mathbf{D}_{0}$ reveals substantial
benefits from finer classification that are not reflected
in the final prediction.
As shown in Fig.~\ref{fig:scaling}(a), increasing the
number of disparity intervals from 40 to 80 reduces
the initial Bad-1 error on ETH3D from 66.97\% to 4.00\%,
without a corresponding improvement in final accuracy.
This discrepancy points to the subsequent refinement
stage as a key bottleneck, suggesting that its current
representational capacity limits the benefits of
improved initialization.

\noindent \textbf{Iterative Refinement.}
To address this bottleneck, we examine two directions
for strengthening the refinement module.
The pixel-level precision required by stereo matching
motivates finer tokenization, which may better capture
fine correspondence details.
Increasing transformer size instead allows us to
examine whether refinement accuracy improves
consistently with model capacity.
As shown in Fig.~\ref{fig:scaling}(b,c), finer tokenization
does not consistently improve accuracy, whereas larger
updaters yield more reliable gains.

Guided by these findings, we increase capacity in the
transformer branch while retaining
feature processing at full resolution.
The resulting updater iteratively updates the recurrent
state and disparity, starting from $\mathbf{h}_{0}$
and $\mathbf{D}_{0}$.
At iteration $t$, the current disparity $\mathbf{D}_{t-1}$
aligns the right-view features with the left view through
horizontal bilinear warping.
The aligned features, left-view features, previous state,
and disparity are concatenated and fused by a pointwise MLP:
\begin{equation}
\begin{aligned}
\widetilde{\mathbf{F}}_{R}^{\,t}
&= \mathcal{W}(\mathbf{F}_{R},\mathbf{D}_{t-1}), \\
\mathbf{z}_{t}
&= \operatorname{MLP}\bigl(
[\mathbf{F}_{L},\widetilde{\mathbf{F}}_{R}^{\,t},
\mathbf{h}_{t-1},\mathbf{D}_{t-1}]
\bigr),
\end{aligned}
\end{equation}
where $\mathcal{W}$ denotes horizontal feature warping
with bilinear sampling, and $[\cdot]$ denotes
channel-wise concatenation.

A local branch with four residual blocks extracts
full-resolution features $\mathbf{l}_{t}$.
In parallel, $\mathbf{z}_{t}$ is tokenized and processed
by $L_2$ transformer blocks.
A DPT decoder reconstructs full-resolution features
$\mathbf{g}_{t}$ from the intermediate transformer outputs.
The three feature maps are concatenated and fused
by a pointwise MLP to update the recurrent state,
followed by residual disparity prediction:
\begin{equation}
\begin{aligned}
\mathbf{h}_{t}
&= \operatorname{MLP}\bigl(
[\mathbf{g}_{t},\mathbf{l}_{t},\mathbf{z}_{t}]
\bigr), \\
\mathbf{D}_{t}
&= \mathbf{D}_{t-1}+\mathcal{H}_{D}(\mathbf{h}_{t}),
\end{aligned}
\end{equation}
where $\mathcal{H}_{D}$ predicts the residual disparity
$\Delta\mathbf{D}_{t}$.

\begin{figure}[tbp]
\centering
\includegraphics[width=.57\linewidth]{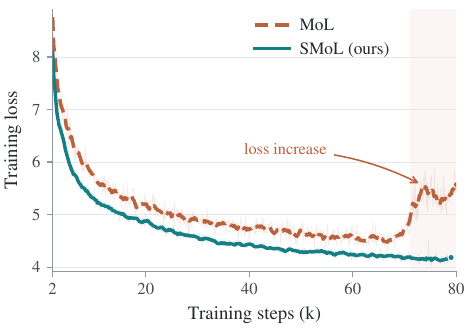}
\caption{Training stability of MoL and SMoL.
The MoL setup exhibits a sharp increase in training
loss at later stages, whereas SMoL maintains stable
convergence over the plotted interval.}
\label{fig:smol}
\end{figure}

\subsection{Simplified Mixture-of-Laplace Loss}
\label{sec: smol}

The Mixture-of-Laplace (MoL) objective, introduced by
SEA-RAFT~\cite{wang2024sea} for optical flow and adopted by
WAFT-Stereo~\cite{wang2026waft} for stereo matching, combines
an uncertainty-aware Laplace component with a unit-scale
component aligned with the commonly used $L_1$ loss:
\begin{equation}
p_t =
\underbrace{
\frac{\pi_{t,1}}{2b_t}
\exp\left(-\frac{e_t}{b_t}\right)
}_{\text{uncertainty component}}
+
\underbrace{
\frac{\pi_{t,2}}{2}\exp(-e_t)
}_{\text{$L_1$-aligned component}},
\label{eq:mol_likelihood}
\end{equation}
where $e_t(\mathbf{x})=
|\mathbf{D}_t(\mathbf{x})-\mathbf{D}_{\mathrm{gt}}(\mathbf{x})|$
is the disparity error at pixel $\mathbf{x}$,
$b_t$ is the predicted scale, and $\pi_{t,1}$ and
$\pi_{t,2}$ are mixture weights summing to one.
All quantities are evaluated per pixel, with spatial
indices omitted for clarity.
Training minimizes the negative log-likelihood over valid pixels.
The uncertainty head $\mathcal{H}_{U}(\cdot)$ is a pointwise
MLP that predicts two mixture logits
$\boldsymbol{\alpha}_t=[\alpha_{t,1},\alpha_{t,2}]
\in\mathbb{R}^{2}$ and a log-scale $s_t$ from the recurrent
state $\mathbf{h}_t$:
\begin{equation}
\begin{gathered}
(\boldsymbol{\alpha}_t,s_t)
= \mathcal{H}_{U}(\mathbf{h}_t), \\
\boldsymbol{\pi}_t
= \operatorname{softmax}(\boldsymbol{\alpha}_t),
\qquad b_t=\exp(s_t).
\end{gathered}
\label{eq:mol_head}
\end{equation}

With this setup, scaling the refinement framework can
lead to unstable optimization, as shown in Fig.~\ref{fig:smol}.
Since disparity and uncertainty are predicted from
shared recurrent features, the uncertainty-head
parameterization also influences optimization of
the refinement network.

To stabilize optimization, we introduce Simplified
Mixture-of-Laplace (SMoL), which retains the likelihood
in Eq.~\ref{eq:mol_likelihood}.
We apply channel-wise LayerNorm (LN) to $\mathbf{h}_t$
to reduce sensitivity to feature magnitudes.
The two-logit softmax depends only on the logit
difference:
$\pi_{t,1}=\sigma(\alpha_{t,1}-\alpha_{t,2})$.
The common offset is therefore redundant.
We directly predict a relative logit $a_t$ and
a log-scale $s_t$, retaining the MLP design of
$\mathcal{H}_{U}$ with two output channels:
\begin{equation}
\begin{gathered}
(a_t,s_t)
= \mathcal{H}_{U}
\bigl(\operatorname{LN}(\mathbf{h}_t)\bigr), \\
\boldsymbol{\pi}_t
= [\sigma(a_t),\,1-\sigma(a_t)],
\qquad b_t=\exp(s_t),
\end{gathered}
\label{eq:smol_head}
\end{equation}
where $\sigma$ denotes the sigmoid function. The per-iteration objective can be formulated as:
\begin{equation}
\mathcal{L}_{\mathrm{SMoL}}^{(t)}
=
-\frac{1}{|\Omega|}
\sum_{\mathbf{x}\in\Omega}
\log p_t(\mathbf{x}),
\label{eq:smol_loss}
\end{equation}
where $\Omega$ denotes valid training pixels and $p_t$ uses
the parameters in Eq.~\ref{eq:smol_head}.
We combine supervision of all refinement predictions with
the initial classification loss:
\begin{equation}
\mathcal{L}
=
\mathcal{L}_{\mathrm{cls}}
+
\sum_{t=1}^{T}
\gamma^{T-t}\mathcal{L}_{\mathrm{SMoL}}^{(t)},
\label{eq:training_loss}
\end{equation}
where $\mathcal{L}_{\mathrm{cls}}$ is the soft cross-entropy
loss for initialization.
We use $T=4$ refinement iterations and $\gamma=0.9$.
As shown in Fig.~\ref{fig:smol} and
Tab.~\ref{tab:mae_ablation}, SMoL avoids the late-stage loss increase observed
with MoL in the plotted runs, enabling more effective model scaling.

\subsection{Training}
\label{sec: training}

\noindent \textbf{Training Data.}
We train SGT on a diverse collection of stereo datasets,
including SceneFlow~\cite{mayer2016large},
FallingThings~\cite{fallingthings},
Sintel~\cite{sintel},
FSD~\cite{wen2025foundationstereozeroshotstereomatching},
CREStereo~\cite{li2022practical},
UnrealStereo4K~\cite{Tosi2021CVPR},
VKITTI2~\cite{cabon2020vkitti2},
Dynamic Replica~\cite{karaev2023dynamicstereo} (training set),
WMGStereo~\cite{yan2025proceduraldatasetgenerationzeroshot},
CARLA Highres~\cite{yang2019hierarchical},
Spring~\cite{Mehl2023_Spring},
TartanAirV2~\cite{tartanair2020iros},
TartanGround~\cite{patel2025tartanground},
InStereo2K~\cite{bao2020instereo2k}
and Rawmantic~\cite{rawmantic2026data}.
The training mixture contains approximately 9.35M annotated
stereo pairs, covering diverse indoor and outdoor scenes.
For zero-shot evaluation, training excludes data from
KITTI \cite{kitti12, kitti15}, ETH3D \cite{eth3d}, and Middlebury \cite{middlebury}.

\noindent \textbf{Implementation Details.}
SGT is implemented in PyTorch and trained on 64
GH200 96GB GPUs.
We use a ViT-S initialization module ($L_1=12$)
and a ViT-L refinement module ($L_2=24$),
both with an $8\times8$ patch size.
Initial classification uses 80 disparity intervals,
corresponding to 81 centers uniformly spaced from
0 to 800 pixels.
The complete model contains approximately 0.7B parameters.

\noindent \textbf{Base Model Pretraining.}
We first train SGT for one epoch (approximately 140K steps)
on the full training mixture using $640\times640$ random crops.
All modules are jointly optimized, including full fine-tuning
of the pretrained DAv2 feature encoder.
The peak learning rate is $2\times10^{-4}$, with a
$0.1\times$ learning-rate multiplier for the feature encoder.
Activation checkpointing is disabled during this stage.

\noindent \textbf{High-Resolution Adaptation.}
Training exclusively on low-resolution crops limits
performance on high-resolution inputs.
However, only approximately 2M training pairs support
larger crops, and adaptation restricted to this subset
does not yield consistent gains across datasets
(Tab.~\ref{tab:mae_ablation}).
We therefore adapt SGT for an additional 50K steps
using mixed-resolution crops from the full training mixture.
Specifically, we use $720\times1280$ crops for high-resolution
datasets and $640\times640$ crops for the remaining datasets.
This exposes the model to larger token grids while preserving
training-data scale and diversity.
We restart optimization with a peak learning rate of
$2\times10^{-5}$ and enable activation checkpointing
to reduce memory consumption.

\section{Experiments}

\subsection{Benchmarks, Metrics, and Baselines}

\noindent \textbf{Benchmarks.}
We evaluate SGT on four real-world stereo benchmarks.
The KITTI 2012~\cite{kitti12} and KITTI 2015~\cite{kitti15}
training sets contain 194 and 200 driving pairs, respectively.
ETH3D~\cite{eth3d} provides 27 grayscale training pairs
covering indoor and outdoor scenes.
Middlebury~\cite{middlebury} contains 15 indoor training
pairs with high-quality ground truth.
Zero-shot evaluation uses these public splits, with
all target data excluded from training and adaptation.

\noindent \textbf{Evaluation Metrics.}
We report EPE (mean absolute disparity error in pixels)
and outlier rates (\%).
D1 counts errors exceeding both 3 pixels and 5\%
of ground-truth disparity, while Bad-$X$ counts
errors above $X$ pixels.

\noindent \textbf{Baselines.}
We re-evaluate official checkpoints using whole-image
inference with common validity masks and metric
implementations, keeping weights fixed across datasets.
Leaderboard comparisons use official scores.

\subsection{Evaluation}

\noindent \textbf{Zero-Shot Generalization.}
Tab.~\ref{tab:comparison_rvc} compares zero-shot
performance across four real-world stereo benchmarks.
SGT achieves the best or joint-best results on eight
of the ten metrics.
On Middlebury, it reduces Bad-2 by 13.2\% and 25.8\%
at quarter and half resolution, respectively,
relative to the strongest compared baselines.
On the ETH3D test leaderboard
(Tab.~\ref{tab:eth_middlebury_benchmark}),
SGT leads all six metrics among the compared zero-shot
methods, reducing Bad-1-Noc by 42.3\% relative to
MatchAttention~\cite{yan2025matchattention}.
Remarkably, without using any ETH3D training data,
SGT surpasses all compared fine-tuned baselines
in Bad-0.5 under both evaluation masks.
These results demonstrate SGT's strong zero-shot
generalization across diverse real-world domains.

\begin{figure}[tbp]
\centering
\includegraphics[width=\linewidth]{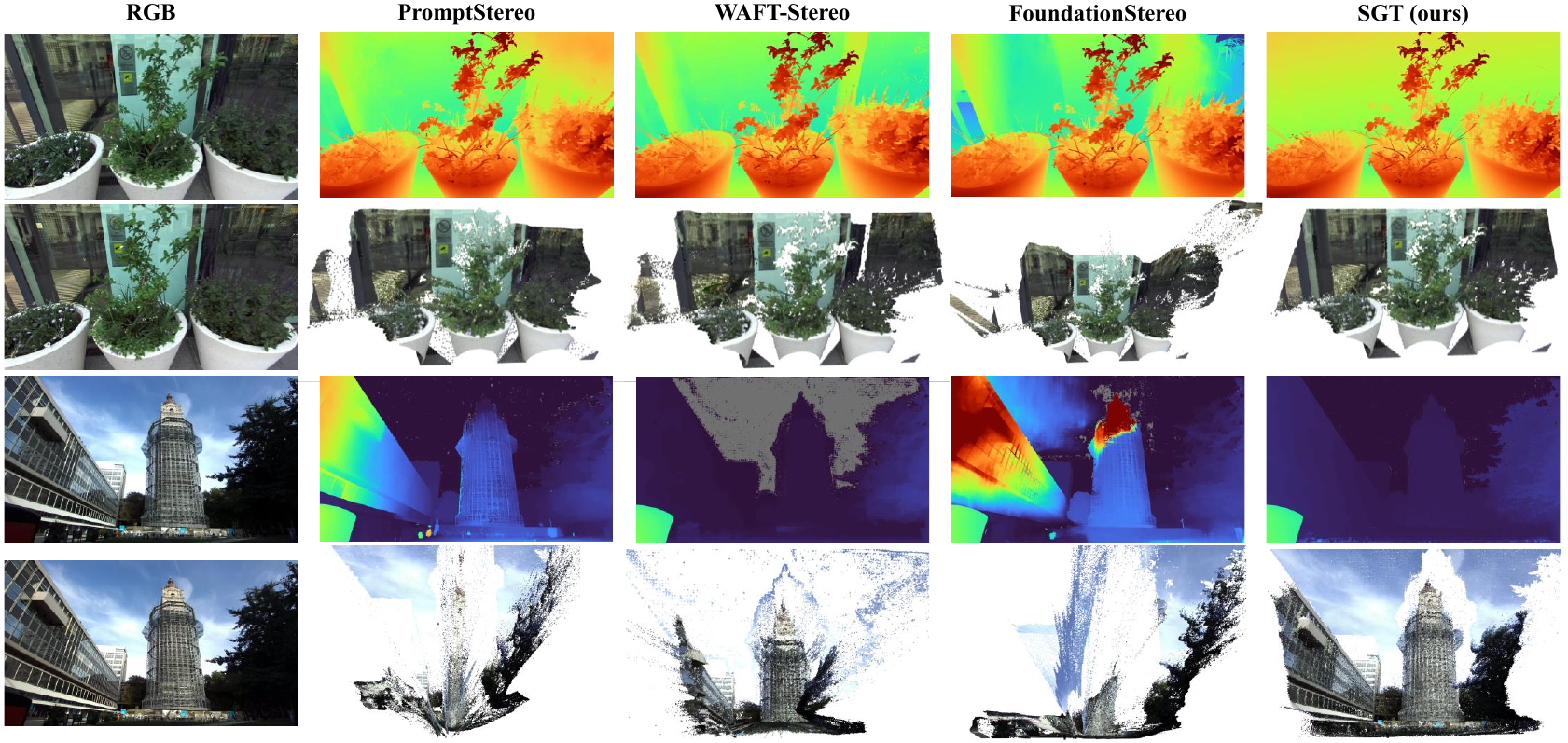}
\caption{{Qualitative comparison of zero-shot stereo
reconstruction on real-world scenes.}
The first column shows the input RGB stereo images.
For each scene, the remaining columns show predicted
disparity maps (top) and reconstructed metric point
clouds (bottom).
Each method uses its checkpoint from
Tab.~\ref{tab:comparison_rvc} without additional fine-tuning.
SGT preserves fine vegetation structures and produces
a more coherent reconstruction of the building scene. More visualization results can be seen in the supplementary material.}
\label{fig:qualitative}
\end{figure}

\begin{table}[tbp]
\caption{{Zero-shot generalization on KITTI 2012 \cite{kitti12},
KITTI 2015 \cite{kitti15}, ETH3D \cite{eth3d}, and Middlebury \cite{middlebury}.}
Q and H denote quarter and half resolution, respectively.
All results use whole-image inference with fixed model weights
and are evaluated on all valid pixels.
EPE is reported in pixels and outlier rates in \%; lower is better.
The \colorbox{best}{\textbf{best}},
\colorbox{hicell}{second-best}, and
\colorbox{thirdcell}{third-best} results among the listed methods
are highlighted, including ties at the reported precision.
Non-occluded results are provided in the supplementary material.}
\label{tab:comparison_rvc}
\centering
\small
\setlength{\tabcolsep}{6pt}

\begin{tabular}{l*{10}{c}}
\toprule
\multirow{2}{*}{Method}
& \multicolumn{2}{c}{KITTI 2012}
& \multicolumn{2}{c}{KITTI 2015}
& \multicolumn{2}{c}{ETH3D}
& \multicolumn{2}{c}{Middlebury (Q)}
& \multicolumn{2}{c}{Middlebury (H)} \\
\cmidrule(lr){2-3}
\cmidrule(lr){4-5}
\cmidrule(lr){6-7}
\cmidrule(lr){8-9}
\cmidrule(lr){10-11}
& EPE & D1
& EPE & D1
& EPE & Bad 1.0
& EPE & Bad 2.0
& EPE & Bad 2.0 \\
\midrule

LAS2-L~\cite{jing2026litestereov2}
& 0.71 & \thirdnum{2.57}
& 0.94 & 3.38
& 0.27 & 2.24
& 1.21 & 9.30
& 2.61 & 11.87 \\

MonSter++~\cite{cheng2025monsterunifiedstereomatching}
& 0.72 & 2.94
& \thirdnum{0.90} & 3.25
& \thirdnum{0.17} & 1.08
& 0.51 & 4.18
& \thirdnum{0.63} & 3.78 \\

BridgeDepth~\cite{guan2025bridgedepth}
& \thirdnum{0.69} & 2.86
& 0.91 & 3.34
& 0.19 & 1.23
& \thirdnum{0.49} & 3.52
& 0.95 & 6.35 \\

PromptStereo~\cite{wang2026promptstereo}
& 0.70 & 2.87
& \second{0.88} & \thirdnum{3.14}
& \second{0.16} & 0.97
& 0.50 & 3.59
& 1.66 & 6.27 \\

FoundationStereo~\cite{wen2025foundationstereozeroshotstereomatching}
& \second{0.67} & \second{2.52}
& \bestnum{0.86} & \bestnum{2.83}
& \thirdnum{0.17} & \thirdnum{0.65}
& \thirdnum{0.49} & \thirdnum{2.58}
& \second{0.56} & \second{2.48} \\

WAFT-Stereo~\cite{wang2026waft}
& \thirdnum{0.69} & 2.73
& \second{0.88} & \second{2.93}
& \bestnum{0.15} & \second{0.52}
& \second{0.43} & \second{2.19}
& 0.64 & \thirdnum{2.72} \\

\midrule
\textbf{SGT (Ours)}
& \bestnum{0.64} & \bestnum{2.48}
& \bestnum{0.86} & \second{2.93}
& \thirdnum{0.17} & \bestnum{0.48}
& \bestnum{0.39} & \bestnum{1.90}
& \bestnum{0.54} & \bestnum{1.84} \\

\bottomrule
\end{tabular}
\end{table}

Fig.~\ref{fig:qualitative} presents qualitative zero-shot
comparisons on stereo pairs captured in real-world scenes,
showing disparity predictions and point-cloud reconstructions.
SGT preserves fine vegetation structures and coherent
building geometry, whereas the baselines exhibit severe
reconstruction artifacts, including stretched surfaces
and fragmented point clouds.
These geometric failures are more apparent in the
3D reconstructions than in the disparity maps.

\noindent \textbf{In-Domain Comparison.}
After benchmark-specific fine-tuning, SGT achieves
the best or joint-best results on ten of the twelve
KITTI metrics among the compared methods
(Tab.~\ref{tab:kitti_benchmark}), including a 10.2\%
relative reduction in KITTI 2012 Bad-2-All over
WAFT-Stereo~\cite{wang2026waft}.
On ETH3D (Tab.~\ref{tab:eth_middlebury_benchmark}),
it achieves the lowest Bad-1-Noc and Bad-0.5-All
rates of 0.13\% and 0.55\%, respectively;
the latter is 22.5\% lower than NBS~\cite{taamazyan2026nbs}.
On Middlebury, SGT obtains the lowest Bad-4-All
rate of 1.59\% among the compared methods.

\begin{table}[tbp]
\caption{{Results on the KITTI 2012 \cite{kitti12}
and KITTI 2015 \cite{kitti15} test sets (online leaderboards).}
All values are outlier rates (\%); lower is better.
The \colorbox{best}{\textbf{best}},
\colorbox{hicell}{second-best}, and
\colorbox{thirdcell}{third-best} results among the listed
methods are highlighted.}
\label{tab:kitti_benchmark}
\centering
\small
\setlength{\tabcolsep}{2pt}

\begin{tabular}{l*{12}{w{c}{28pt}}}
\toprule
\multirow{3}{*}{Method}
& \multicolumn{6}{c}{KITTI 2012 (test)}
& \multicolumn{6}{c}{KITTI 2015 (test)} \\
& \multicolumn{3}{c}{Noc}
& \multicolumn{3}{c}{All}
& \multicolumn{3}{c}{Noc}
& \multicolumn{3}{c}{All} \\
\cmidrule(lr){2-4}
\cmidrule(lr){5-7}
\cmidrule(lr){8-10}
\cmidrule(lr){11-13}
& Bad 2.0 & Bad 3.0 & Bad 4.0
& Bad 2.0 & Bad 3.0 & Bad 4.0
& D1-bg & D1-fg & D1
& D1-bg & D1-fg & D1 \\
\midrule

CREStereo~\cite{li2022practical}
& 1.72 & 1.14 & 0.90
& 2.18 & 1.46 & 1.14
& 1.33 & 2.60 & 1.54
& 1.45 & 2.86 & 1.69 \\

IGEV-Stereo~\cite{xu2023iterative}
& 1.71 & 1.12 & 0.88
& 2.17 & 1.44 & 1.12
& 1.27 & 2.62 & 1.49
& 1.38 & 2.67 & 1.59 \\

Selective-IGEV~\cite{wang2024selective}
& 1.59 & 1.07 & 0.84
& 2.05 & 1.38 & 1.07
& 1.22 & 2.55 & 1.44
& 1.33 & 2.61 & 1.55 \\

NMRF-Stereo~\cite{guan2024neural}
& 1.59 & 1.01 & 0.78
& 2.07 & 1.35 & 1.03
& 1.18 & 2.90 & 1.46
& 1.28 & 3.07 & 1.57 \\

MoCha-Stereo~\cite{chen2024mocha}
& 1.64 & 1.06 & 0.81
& 2.07 & 1.36 & 1.03
& 1.24 & \thirdnum{2.42} & 1.44
& 1.36 & \second{2.43} & 1.53 \\

IGEV++~\cite{xu2025igev++}
& 1.56 & 1.04 & 0.81
& 2.03 & 1.36 & 1.06
& 1.20 & 2.54 & 1.42
& 1.31 & 2.54 & 1.51 \\

DEFOM-Stereo~\cite{jiang2025defomstereodepthfoundationmodel}
& 1.43 & 0.94 & 0.72
& 1.79 & 1.18 & 0.90
& 1.15 & \bestnum{2.24} & 1.33
& 1.25 & \bestnum{2.23} & 1.41 \\

BridgeDepth~\cite{guan2025bridgedepth}
& 1.32 & 0.83 & 0.64
& \thirdnum{1.65} & \thirdnum{1.03} & \thirdnum{0.77}
& 1.05 & 2.62 & \thirdnum{1.31}
& 1.13 & 2.73 & 1.40 \\

MonSter++~\cite{cheng2025monsterunifiedstereomatching}
& \thirdnum{1.30} & \thirdnum{0.79} & \thirdnum{0.60}
& 1.70 & 1.07 & 0.81
& \thirdnum{1.02} & 2.67 & \second{1.29}
& \thirdnum{1.12} & 2.65 & \thirdnum{1.37} \\

PromptStereo~\cite{wang2026promptstereo}
& 1.32 & 0.84 & 0.65
& 1.69 & 1.09 & 0.83
& 1.04 & 2.76 & 1.32
& \thirdnum{1.12} & 2.85 & 1.41 \\

WAFT-Stereo~\cite{wang2026waft}
& \second{1.18} & \second{0.77} & \second{0.59}
& \second{1.47} & \second{0.95} & \second{0.73}
& \second{0.98} & \second{2.34} & \bestnum{1.21}
& \second{1.05} & \thirdnum{2.47} & \second{1.28} \\

\midrule
\textbf{SGT (Ours)}
& \bestnum{1.04} & \bestnum{0.68} & \bestnum{0.52}
& \bestnum{1.32} & \bestnum{0.85} & \bestnum{0.65}
& \bestnum{0.93} & 2.59 & \bestnum{1.21}
& \bestnum{1.00} & 2.66 & \bestnum{1.27} \\

\bottomrule
\end{tabular}
\end{table}

\begin{table}[tbp]
\caption{Results on the ETH3D~\cite{eth3d}
and Middlebury~\cite{middlebury} test sets
(online leaderboard).
All values are outlier rates (\%); lower is better.
The upper and lower blocks report fine-tuned and
zero-shot results, respectively.
The \colorbox{best}{\textbf{best}},
\colorbox{hicell}{second-best}, and
\colorbox{thirdcell}{third-best} fine-tuned results
are highlighted.
The best zero-shot result in each column is bold.}
\label{tab:eth_middlebury_benchmark}
\centering
\small
\setlength{\tabcolsep}{1.2pt}

\begin{tabular}{lc*{10}{c}}
\toprule
\multirow{3}{*}{Method}
& \multirow{3}{*}{Zero-shot}
& \multicolumn{6}{c}{ETH3D (test)}
& \multicolumn{4}{c}{Middlebury (test)} \\
& & \multicolumn{3}{c}{Noc}
& \multicolumn{3}{c}{All}
& \multicolumn{2}{c}{Noc}
& \multicolumn{2}{c}{All} \\
\cmidrule(lr){3-5}
\cmidrule(lr){6-8}
\cmidrule(lr){9-10}
\cmidrule(lr){11-12}
& & Bad 0.5 & Bad 1.0 & Bad 2.0
& Bad 0.5 & Bad 1.0 & Bad 2.0
& Bad 2.0 & Bad 4.0
& Bad 2.0 & Bad 4.0 \\
\midrule

Selective-IGEV~\cite{wang2024selective}
& $\times$
& 3.06 & 1.23 & 0.22
& 3.46 & 1.56 & 0.51
& 2.51 & 1.36
& 6.04 & 3.74 \\

DEFOM-Stereo~\cite{jiang2025defomstereodepthfoundationmodel}
& $\times$
& 2.21 & 0.70 & 0.14
& 2.43 & 0.78 & 0.19
& 2.39 & 1.22
& 5.02 & 3.02 \\

BridgeDepth~\cite{guan2025bridgedepth}
& $\times$
& 1.59 & 0.38 & 0.11
& 1.76 & 0.50 & 0.16
& 3.78 & 1.61
& 6.92 & 3.48 \\

MonSter++~\cite{cheng2025monsterunifiedstereomatching}
& $\times$
& 1.28 & 0.25 & 0.09
& 1.59 & 0.45 & 0.23
& 2.60 & 1.18
& 6.40 & 3.52 \\

MatchAttention~\cite{yan2025matchattention}
& $\times$
& 1.70 & 0.70 & 0.17
& 1.90 & 0.79 & 0.20
& 1.85 & 0.91
& 4.90 & 3.02 \\

FoundationStereo~\cite{wen2025foundationstereozeroshotstereomatching}
& $\times$
& 1.26 & 0.26 & 0.08
& 1.56 & 0.48 & 0.26
& 1.84 & 1.04
& 4.26 & 2.72 \\

S2M2-XL~\cite{min2025s2m2}
& $\times$
& \thirdnum{0.93} & \thirdnum{0.22} & \second{0.06}
& \thirdnum{1.03} & \second{0.26} & \thirdnum{0.08}
& \second{1.15} & \bestnum{0.54}
& \second{2.94} & \second{1.63} \\

DepthFocus~\cite{min2026depthfocus}
& $\times$
& 1.04 & 0.25 & \thirdnum{0.07}
& 1.14 & \thirdnum{0.29} & 0.09
& \bestnum{1.00} & \second{0.60}
& \bestnum{2.73} & \thirdnum{1.67} \\

NBS~\cite{taamazyan2026nbs}
& $\times$
& \second{0.65} & \second{0.14} & \bestnum{0.04}
& \second{0.71} & \bestnum{0.16} & \bestnum{0.04}
& 2.39 & \thirdnum{0.80}
& 4.22 & 1.73 \\

WAFT-Stereo~\cite{wang2026waft}
& $\times$
& -- & -- & --
& -- & -- & --
& 2.53 & 1.05
& 4.39 & 2.15 \\

\textbf{SGT (Ours)}
& $\times$
& \bestnum{0.48} & \bestnum{0.13} & \bestnum{0.04}
& \bestnum{0.55} & \bestnum{0.16} & \second{0.06}
& \thirdnum{1.82} & 0.82
& \thirdnum{3.13} & \bestnum{1.59} \\

\midrule

FoundationStereo~\cite{wen2025foundationstereozeroshotstereomatching}
& $\checkmark$
& 2.31 & 1.52 & 0.66
& 2.80 & 1.96 & 1.07
& -- & --
& -- & -- \\

WAFT-Stereo~\cite{wang2026waft}
& $\checkmark$
& 0.89 & 0.28 & 0.07
& 0.97 & 0.31 & 0.07
& -- & --
& -- & -- \\

MatchAttention~\cite{yan2025matchattention}
& $\checkmark$
& 1.05 & 0.26 & 0.09
& 1.16 & 0.30 & 0.11
& -- & --
& -- & -- \\

\textbf{SGT (Ours)}
& $\checkmark$
& \textbf{0.58} & \textbf{0.15} & \textbf{0.05}
& \textbf{0.67} & \textbf{0.18} & \textbf{0.06}
& -- & --
& -- & -- \\

\bottomrule
\end{tabular}
\end{table}

\noindent \textbf{Video Stereo Comparison.}
We additionally compare SGT with video stereo methods
on Dynamic Replica and Infinigen SV under a shared
scoring protocol (Tab.~\ref{tab:video_benchmark}).
Despite using no dedicated temporal modeling module,
SGT achieves the lowest errors among the compared methods
on all reported spatial and temporal metrics.
Relative to Stereo Any Video~\cite{jing2025stereovideotemporallyconsistent},
it reduces TEPE by 30.7\% and 24.8\% on the two benchmarks,
respectively, demonstrating strong temporal consistency
alongside accurate disparity estimation.

\begin{table}[tbp]
\caption{Video evaluation on test set of Dynamic Replica \cite{karaev2023dynamicstereo}
(20 sequences) and Infinigen SV \cite{jing2024matchstereovideosbidirectional} (30 sequences).
All methods use the protocol in \cite{jing2025stereovideotemporallyconsistent}.
T-bad1 denotes temporal bad-1 (\%); lower is better
for all metrics. Best results are bold.}
\label{tab:video_benchmark}
\centering
\small
\setlength{\tabcolsep}{2pt}

\begin{tabular}{@{}lcccccc@{}}
\toprule
\multirow{2}{*}{Model}
& \multicolumn{3}{c}{Dynamic Replica}
& \multicolumn{3}{c}{Infinigen SV} \\
\cmidrule(lr){2-4}
\cmidrule(lr){5-7}
& TEPE & T-bad1 & EPE
& TEPE & T-bad1 & EPE \\
\midrule

DynamicStereo~\cite{karaev2023dynamicstereo}
& 0.077 & 0.76 & 0.25
& 1.839 & 14.91 & 4.28 \\

BiDAStereo~\cite{jing2024matchstereovideos}
& 0.080 & 0.70 & 0.31
& 1.730 & 13.76 & 3.47 \\

StereoAnyVideo~\cite{jing2025stereovideotemporallyconsistent}
& 0.046 & 0.57 & 0.14
& 1.514 & 13.34 & 2.39 \\

\midrule
\textbf{SGT (Ours)}
& \textbf{0.032} & \textbf{0.24} & \textbf{0.11}
& \textbf{1.138} & \textbf{10.51} & \textbf{1.20} \\

\bottomrule
\end{tabular}

\end{table}

\subsection{Comparison with 3D Foundation Models}
We compare SGT with 3D foundation models on metric
depth estimation using ETH3D and Middlebury (H).
Stereo disparities are converted to metric depth
using camera calibration.
As shown in Tab.~\ref{tab:metric_depth}, SGT substantially
outperforms DA3-Metric, VGGT, and VGGT-$\Omega$
on both datasets.
Among all compared methods, it achieves the best or
joint-best results on five of the six reported metrics,
including the lowest RMSE on ETH3D
and Middlebury.

\begin{table}[tbp]
\caption{Metric depth estimation on ETH3D and Middlebury (H).
Stereo disparities are converted to depth using camera calibration.
We evaluate all valid ground-truth pixels, reporting AbsRel ($\downarrow$),
RMSE in metres ($\downarrow$), and $\delta_1$ ($\uparrow$). Best results are bold.}
\label{tab:metric_depth}
\centering
\small
\setlength{\tabcolsep}{2pt}

\begin{tabular}{lcccccc}
\toprule
\multirow{2}{*}{Model}
& \multicolumn{3}{c}{ETH3D}
& \multicolumn{3}{c}{Middlebury (H)} \\
\cmidrule(lr){2-4}
\cmidrule(lr){5-7}
& AbsRel & RMSE & $\delta_1$
& AbsRel & RMSE & $\delta_1$ \\
\midrule

DA3-Metric~\cite{lin2025depth}
& 0.214 & 1.499 & 0.631 & 0.230 & 0.630 & 0.733 \\

VGGT~\cite{wang2025vggt}
& 0.234 & 2.008 & 0.617 & 0.168 & 0.455 & 0.774 \\

VGGT-$\Omega$~\cite{wang2026vggt}
& 0.138 & 1.288 & 0.784 & 0.338 & 0.894 & 0.441 \\

\midrule

Found. Stereo~\cite{wen2025foundationstereozeroshotstereomatching}
& \textbf{0.028} & 0.799 & 0.995 & \textbf{0.003} & 0.055 & \textbf{0.998} \\

WAFT-Stereo~\cite{wang2026waft}
& 0.031 & 0.835 & 0.996 & 0.004 & 0.054 & \textbf{0.998} \\

\midrule
\textbf{SGT (Ours)}
& 0.031 & \textbf{0.777} & \textbf{0.996} & \textbf{0.003} & \textbf{0.052} & \textbf{0.998} \\

\bottomrule
\end{tabular}
\end{table}

\subsection{Ablation Study}

To limit training cost, we use a compact setup~\cite{wang2026waft} with
DAv2-S, 48-channel features, and a global batch size
of 32 trained for 100K in Tab.~\ref{tab:mae_ablation}(a--f).
Panels (g--i) use DAv2-L, 128-channel features and follow
the full-data training recipe.
All ablations use the same random seed.

\begin{table}[tbp]
\centering
\caption{Ablation study on KITTI 2012~\cite{kitti12} (K12),
KITTI 2015~\cite{kitti15} (K15), ETH3D~\cite{eth3d} (E),
and Middlebury (H)~\cite{middlebury} (M).
We report D1 for KITTI, Bad 1 for ETH3D, and Bad 2 for
Middlebury over all valid pixels (\%; lower is better).
Panels (a--f) use a DAv2-S encoder~\cite{yang2024depth2}
with 48-channel dense features, trained for 100K iterations
with batch size 32 on a 1.6M-sample synthetic subset~\cite{
wen2025foundationstereozeroshotstereomatching,
li2022practical,
mayer2016large, tartanair2020iros}.
Panels (g--i) use 128-channel features and DAv2-L as
the default encoder under the full-data training recipe,
with encoder and adaptation-data variations indicated.
Default design choices are marked in
\colorbox{gray!20}{gray}.}
\label{tab:mae_ablation}

\captionsetup[subtable]{position=top,justification=raggedright,singlelinecheck=false,skip=3pt}
\setlength{\tabcolsep}{1.25pt}
\renewcommand{\arraystretch}{1.08}
\small

\begin{subtable}[t]{.32\linewidth}
\centering
\parbox[t][33pt][t]{\linewidth}{%
  \caption{Framework resolution. $\Delta$ denotes
  Half$-$Full in percentage points. Full resolution is effective.}%
}\par
\begin{tabular}{>{\footnotesize}w{l}{\dimexpr\linewidth-74pt-10\tabcolsep\relax}*{4}{w{c}{18.5pt}}}
\toprule
resolution & K12 & K15 & E & M \\
\midrule
Half & 2.82 & 3.28 & 1.06 & 5.41 \\
\rowcolor{gray!20} Full & \textbf{2.76} & \textbf{3.12} & \textbf{0.95} & \textbf{4.89} \\
$\Delta$ & $0.06$ & $0.16$ & $0.11$ & $0.52$ \\
\bottomrule
\end{tabular}
\end{subtable}%
\hfill%
\begin{subtable}[t]{.32\linewidth}
\centering
\parbox[t][33pt][t]{\linewidth}{%
  \caption{Patch size. Finer tokenization does not
  consistently improve accuracy.}%
}\par
\begin{tabular}{>{\footnotesize}w{l}{\dimexpr\linewidth-74pt-10\tabcolsep\relax}*{4}{w{c}{18.5pt}}}
\toprule
patch size & K12 & K15 & E & M \\
\midrule
16 & 2.82 & 3.15 & 1.11 & 5.47 \\
\rowcolor{gray!20} 8 & \textbf{2.76} & \textbf{3.12} & \textbf{0.95} & 4.89 \\
4 & 2.79 & 3.17 & 1.10 & \textbf{4.74} \\
\bottomrule
\end{tabular}
\end{subtable}%
\hfill%
\begin{subtable}[t]{.32\linewidth}
\centering
\parbox[t][33pt][t]{\linewidth}{%
  \caption{Updater capacity. Larger transformer updaters
  yield better overall accuracy.}%
}\par
\begin{tabular}{>{\footnotesize}w{l}{\dimexpr\linewidth-74pt-10\tabcolsep\relax}*{4}{w{c}{18.5pt}}}
\toprule
iterative blocks & K12 & K15 & E & M \\
\midrule
ViT-S-12 & 2.76 & 3.12 & 0.95 & 4.89 \\
ViT-B-12 & 2.71 & 3.17 & 0.89 & 4.83 \\
\rowcolor{gray!20} ViT-L-24 & \textbf{2.66} & \textbf{3.02} & \textbf{0.83} & \textbf{4.29} \\
\bottomrule
\end{tabular}
\end{subtable}%

\par\medskip

\begin{subtable}[t]{.32\linewidth}
\centering
\parbox[t][33pt][t]{\linewidth}{%
  \caption{Local feature processing. Stronger local modules
  do not yield consistent gains.}%
}\par
\begin{tabular}{>{\footnotesize}w{l}{\dimexpr\linewidth-74pt-10\tabcolsep\relax}*{4}{w{c}{18.5pt}}}
\toprule
case & K12 & K15 & E & M \\
\midrule
\rowcolor{gray!20} ResBlock$\times$4 & 2.76 & \textbf{3.12} & \textbf{0.95} & 4.89 \\
NAFBlock$\times$4\textsuperscript{\cite{chen2022simple}} & 2.75 & 3.16 & 0.98 & 5.09 \\
ResBlock$\times$8 & \textbf{2.68} & 3.15 & 0.97 & \textbf{4.73} \\
\bottomrule
\end{tabular}
\end{subtable}%
\hfill%
\begin{subtable}[t]{.32\linewidth}
\centering
\parbox[t][33pt][t]{\linewidth}{%
  \caption{Decoder simplification. Simpler decoders
  increase errors across benchmarks.}%
}\par
\begin{tabular}{>{\footnotesize}w{l}{\dimexpr\linewidth-74pt-10\tabcolsep\relax}*{4}{w{c}{18.5pt}}}
\toprule
case & K12 & K15 & E & M \\
\midrule
\rowcolor{gray!20} DPT & \textbf{2.76} & \textbf{3.12} & \textbf{0.95} & \textbf{4.89} \\
LiteDPT & 2.89 & 3.35 & 1.12 & 4.94 \\
MLP & 2.90 & 3.39 & 1.57 & 6.02 \\
\bottomrule
\end{tabular}
\end{subtable}%
\hfill%
\begin{subtable}[t]{.32\linewidth}
\centering
\parbox[t][33pt][t]{\linewidth}{%
  \caption{Small-model loss. MoL and SMoL achieve
  comparable accuracy with a ViT-S updater.}%
}\par
\begin{tabular}{>{\footnotesize}w{l}{\dimexpr\linewidth-74pt-10\tabcolsep\relax}*{4}{w{c}{18.5pt}}}
\toprule
loss & K12 & K15 & E & M \\
\midrule
$L_1$ & 2.85 & 3.48 & 1.07 & 6.83 \\
MoL & \textbf{2.68} & \textbf{3.08} & 0.96 & 5.08 \\
\rowcolor{gray!20} SMoL & 2.76 & 3.12 & \textbf{0.95} & \textbf{4.89} \\
\bottomrule
\end{tabular}
\end{subtable}%

\par\medskip

\begin{subtable}[t]{.32\linewidth}
\centering
\parbox[t][33pt][t]{\linewidth}{%
  \caption{Large-model loss. SMoL stabilizes training
  at larger model scales.}%
}\par
\begin{tabular}{>{\footnotesize}w{l}{\dimexpr\linewidth-74pt-10\tabcolsep\relax}*{4}{w{c}{18.5pt}}}
\toprule
loss & K12 & K15 & E & M \\
\midrule
MoL & 3.32 & 3.28 & 2.00 & 9.60 \\
MoL + LN & 2.66 & \textbf{2.83} & 0.50 & 2.34 \\
\rowcolor{gray!20} SMoL & \textbf{2.52} & 2.85 & \textbf{0.45} & \textbf{2.11} \\
\bottomrule
\end{tabular}
\end{subtable}%
\hfill%
\begin{subtable}[t]{.32\linewidth}
\centering
\parbox[t][33pt][t]{\linewidth}{%
  \caption{Encoder prior. DAv2 performs best
  under the full-data training recipe.}%
}\par
\begin{tabular}{>{\footnotesize}w{l}{\dimexpr\linewidth-74pt-10\tabcolsep\relax}*{4}{w{c}{18.5pt}}}
\toprule
prior & K12 & K15 & E & M \\
\midrule
\rowcolor{gray!20} DAv2 & \textbf{2.52} & \textbf{2.85} & \textbf{0.45} & \textbf{2.11} \\
DAv3-Mono & 3.01 & 3.31 & 0.67 & 2.26 \\
VGGT-$\Omega$ & 2.76 & 3.09 & 0.77 & 2.54 \\
\bottomrule
\end{tabular}
\end{subtable}%
\hfill%
\begin{subtable}[t]{.32\linewidth}
\centering
\parbox[t][33pt][t]{\linewidth}{%
  \caption{Resolution adaptation. Mixed training balances accuracy across benchmarks.}%
}\par
\begin{tabular}{>{\footnotesize}w{l}{\dimexpr\linewidth-74pt-10\tabcolsep\relax}*{4}{w{c}{18.5pt}}}
\toprule
resolution & K12 & K15 & E & M \\
\midrule
640$\times$640 (9M) & 2.52 & \textbf{2.85} & \textbf{0.45} & 2.11 \\
720$\times$1280 (2M) & 2.62 & 2.97 & 0.54 & \textbf{1.80} \\
\rowcolor{gray!20} mixed (9M) & \textbf{2.48} & 2.93 & 0.48 & 1.84 \\
\bottomrule
\end{tabular}
\end{subtable}%
\end{table}

\noindent \textbf{Architecture Design.}
Full-resolution processing reduces errors across all
four benchmarks (Tab.~\ref{tab:mae_ablation}(a)).
We then compare finer tokenization, larger transformer
updaters, and stronger local convolutional branches
(Tab.~\ref{tab:mae_ablation}(b--d)).
The ViT-L updater yields the best overall accuracy,
whereas finer tokens and stronger local modules
provide only dataset-specific gains.
Simpler decoders increase errors across benchmarks
(Tab.~\ref{tab:mae_ablation}(e)), supporting DPT decoding.

\noindent \textbf{Refinement Loss.}
MoL and SMoL perform comparably with a ViT-S updater
(Tab.~\ref{tab:mae_ablation}(f)).
In the large-model setting, however, MoL exhibits
unstable optimization, whereas SMoL maintains stable
convergence (Fig.~\ref{fig:smol})
and reduces Middlebury Bad-2 from 9.60\% to 2.11\%
(Tab.~\ref{tab:mae_ablation}(g)).
LN accounts for most of this accuracy gain,
while the simplified head further improves
three of the four benchmarks.

\noindent \textbf{Encoder Prior.}
As shown in Tab.~\ref{tab:mae_ablation}(h), under the full-data training recipe,
DAv2~\cite{yang2024depth2} outperforms
DAv3-Mono~\cite{lin2025depth} and
VGGT-$\Omega$~\cite{wang2026vggt} across all four
benchmarks.
Better performance on their original tasks does not
necessarily translate into better stereo transfer.

\noindent \textbf{Resolution Adaptation.}
Adaptation on the 2M high-resolution subset improves
Middlebury Bad-2 to 1.80\%, but degrades KITTI and ETH3D
(Tab.~\ref{tab:mae_ablation}(i)).
By retaining the full training mixture,
mixed-resolution adaptation preserves most of the
high-resolution gain on Middlebury, achieving
1.84\% Bad-2 while reducing KITTI and ETH3D errors
relative to high-resolution-only adaptation.

\section{Conclusion}
We presented SGT and demonstrated an effective path
to scaling transformers for full-resolution stereo matching.
Future work could investigate whether the observed
gains extend to larger models with 1B or even 10B
parameters.
Further progress also depends on training data,
whose scale and coverage remain practical limitations.
In particular, high-resolution stereo pairs and scenes
containing transparent objects are underrepresented
in the current training mixture.
Expanding the quantity and diversity of such data
will be important for supporting larger models and
improving generalization to challenging scenarios.
While this work focuses on model scaling and accuracy,
improving inference efficiency
remains an important direction for future work.

\section{Acknowledgements}
S. Zafeiriou and part of this research were funded by the
EPSRC Project GNOMON (EP/X011364/1) and a Turing
AI Fellowship (EP/Z534699/1). J. Deng was supported by the
NVIDIA Academic Grant.

The authors acknowledge the use of resources provided by the Isambard-AI National AI Research Resource (AIRR). Isambard-AI is operated by the University
of Bristol and is funded by the UK Government’s Department for Business, Innovation, Science and Trade via UK Research and Innovation; and the Science and Technology Facilities Council [ST/AIRR/I-A-I/1023].

{
  \small
  \bibliographystyle{plainnat}
  \bibliography{example}
}

\appendixpage
\suppressfloats[t]
\appendix

\section{ETH3D Leaderboard}
\begin{figure}[!htbp]
\centering
\includegraphics[width=\linewidth]{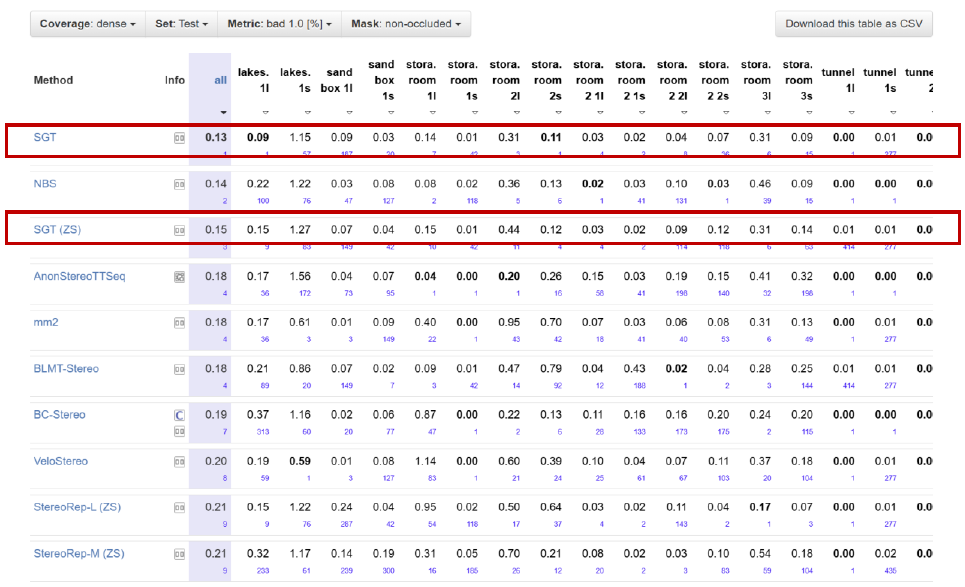}
\caption{ETH3D test leaderboard under Bad-1-Noc.
SGT ranks first after fine-tuning and third
without target-domain training, achieving the best
zero-shot result at the time of submission.}
\label{fig:supp_eth}
\end{figure}

At the time of submission, our fine-tuned model ranks
1st on the ETH3D leaderboard, outperforming
both published and unpublished works. The screenshot is
shown in Fig.~\ref{fig:supp_eth}.

\section{KITTI Leaderboard}
\begin{figure}[!htbp]
\centering
\includegraphics[width=\linewidth]{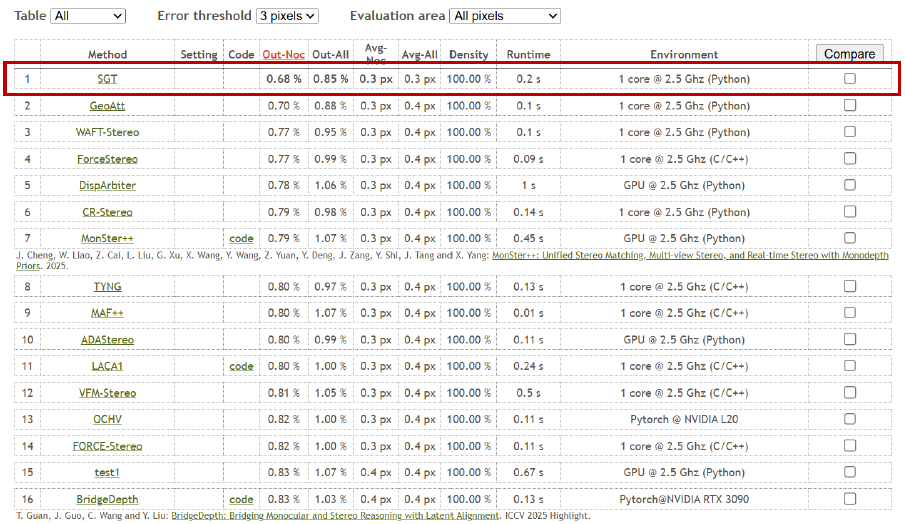}
\caption{KITTI 2012 leaderboard screenshot. Our fine-tuned foundation model (red box) ranks 1st at the time of submission.}
\label{fig:supp_kitti12}
\end{figure}

\begin{figure}[!htbp]
\centering
\includegraphics[width=\linewidth]{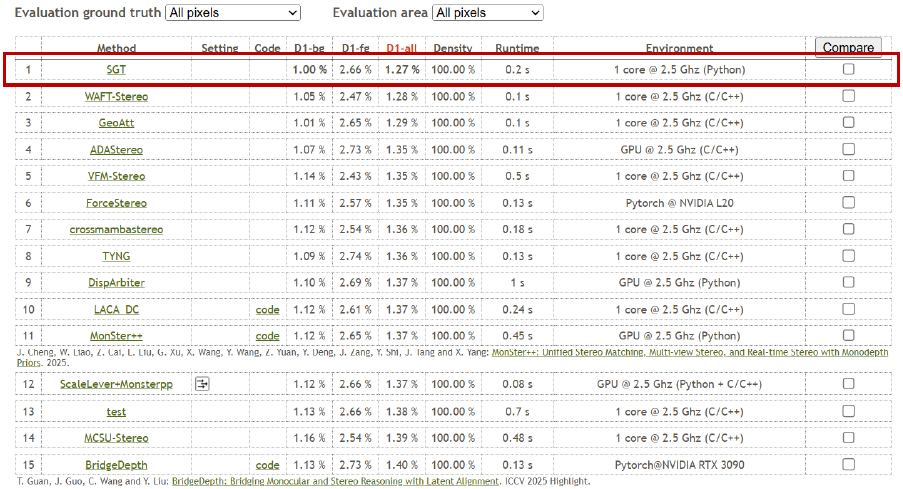}
\caption{KITTI 2015 leaderboard screenshot. Our fine-tuned foundation model (red box) ranks 1st at the time of submission.}
\label{fig:supp_kitti15}
\end{figure}

At the time of submission, our fine-tuned model ranks
1st on the KITTI 2012 and KITTI 2015 leaderboard, significantly outperforming
both published and unpublished works. The screenshots are
shown in Figs.~\ref{fig:supp_kitti12} and \ref{fig:supp_kitti15}.

\FloatBarrier
\section{Derivation and Implementation of SMoL}
\label{sec:smol_supp}

This section details the transition from the
Mixture-of-Laplace (MoL) objective to our Simplified
Mixture-of-Laplace (SMoL).
SMoL preserves the mixture likelihood while modifying
uncertainty prediction through input normalization
and a relative-logit parameterization.

\noindent \textbf{Original MoL formulation.}
Stereo matching involves spatially varying uncertainty,
particularly in occluded, weakly textured, and repetitive
regions.
The MoL objective introduced by
SEA-RAFT~\cite{wang2024sea} and adopted by
WAFT-Stereo~\cite{wang2026waft} provides a probabilistic
formulation for handling such variation.
We first review its connection to standard $L_1$
supervision.

For a valid pixel at refinement iteration $t$, let
$e_t=|D_t-D_{\mathrm{gt}}|$ denote the absolute disparity
error, with spatial indices omitted.
A Laplace distribution centered at the predicted
disparity gives the likelihood
\begin{equation}
p_{\mathrm{Lap}}
=
\frac{1}{2b_t}
\exp\left(-\frac{e_t}{b_t}\right),
\label{eq:supp_single_laplace}
\end{equation}
where $b_t>0$ is the scale.
Its negative log-likelihood is
\begin{equation}
\ell_{\mathrm{Lap}}
=
\frac{e_t}{b_t}+\log b_t+\log 2.
\label{eq:supp_laplace_nll}
\end{equation}
Fixing $b_t=1$ recovers the $L_1$ objective up to
the constant $\log 2$.
Learning $b_t$ instead allows the model to adjust
the residual penalty at each pixel.
A larger scale reduces the contribution of the
residual term, while $\log b_t$ penalizes increasing
the scale.
Optimization therefore involves both improving
disparity estimates and adjusting their predicted
uncertainty.

In the stereo configuration considered here,
MoL combines this adaptive component with a fixed
unit-scale component:
\begin{equation}
p_t =
\underbrace{
\frac{\pi_{t,1}}{2b_t}
\exp\left(-\frac{e_t}{b_t}\right)
}_{\text{uncertainty-aware component}}
+
\underbrace{
\frac{\pi_{t,2}}{2}\exp(-e_t)
}_{\text{$L_1$-aligned component}},
\label{eq:supp_mol_likelihood}
\end{equation}
where $\pi_{t,1}$ and $\pi_{t,2}$ are nonnegative
mixture weights satisfying
$\pi_{t,1}+\pi_{t,2}=1$.
The learned-scale component supports adaptive residual
weighting, while the unit-scale component provides
a fixed-scale reference aligned with $L_1$ supervision.
Their mixture weights are predicted for each pixel.

The per-pixel objective is
\begin{equation}
\ell_t=-\log p_t,
\label{eq:supp_mol_pixel_loss}
\end{equation}
which is averaged over valid training pixels.
The component densities are combined before taking
the logarithm, so MoL differs from a weighted sum
of an uncertainty loss and an $L_1$ loss.
Both components jointly determine the supervision
applied to each disparity prediction.

The uncertainty head $\mathcal{H}_{U}(\cdot)$ is a
pointwise MLP operating on the recurrent features
$\mathbf{h}_t$.
In the baseline, its effective outputs are two mixture
logits
$\boldsymbol{\alpha}_t=
[\alpha_{t,1},\alpha_{t,2}]\in\mathbb{R}^{2}$
and one log-scale $s_t$:
\begin{equation}
\begin{gathered}
(\boldsymbol{\alpha}_t,s_t)
=
\mathcal{H}_{U}(\mathbf{h}_t),\\
\boldsymbol{\pi}_t
=
\operatorname{softmax}(\boldsymbol{\alpha}_t),
\qquad
b_t=\exp(s_t).
\end{gathered}
\label{eq:supp_mol_head}
\end{equation}
The softmax produces valid mixture weights, while
the exponential ensures a positive scale.
Disparity and uncertainty are jointly optimized
through the likelihood, with gradients from both
branches propagating into the shared recurrent features.

\noindent \textbf{Relative-logit parameterization.}
The mixture weights depend only on the difference
between the two logits.
Defining $a_t=\alpha_{t,1}-\alpha_{t,2}$ gives
\begin{equation}
\begin{gathered}
\pi_{t,1}
=
\frac{\exp(\alpha_{t,1})}
{\exp(\alpha_{t,1})+\exp(\alpha_{t,2})}
=
\sigma(a_t),\\
\pi_{t,2}=1-\sigma(a_t),
\end{gathered}
\label{eq:supp_relative_logit}
\end{equation}
where $\sigma$ denotes the sigmoid function.

Let $m_t=(\alpha_{t,1}+\alpha_{t,2})/2$.
The original logits can be written as
$[m_t+a_t/2,m_t-a_t/2]$.
Since softmax is invariant to a common offset,
\begin{equation}
\operatorname{softmax}
\left(
\begin{bmatrix}
m_t+a_t/2\\
m_t-a_t/2
\end{bmatrix}
\right)
=
\operatorname{softmax}
\left(
\begin{bmatrix}
a_t/2\\
-a_t/2
\end{bmatrix}
\right).
\label{eq:supp_logit_equivalence}
\end{equation}
Thus, $m_t$ does not affect the likelihood.
Predicting $a_t$ directly represents the same mixture
weights with one scalar, reducing the effective
uncertainty outputs from three to two:
$a_t$ and $s_t$.
This simplifies the parameterization while preserving
the family of mixture distributions.

\noindent \textbf{Input normalization.}
The uncertainty head receives features shared with
disparity refinement.
Changes in their magnitude during training can also
affect the predicted mixture weights and scales.
We apply LayerNorm independently at each pixel,
normalizing across feature channels before
uncertainty prediction.

For a feature vector $\mathbf{h}\in\mathbb{R}^{C}$,
the channel statistics and standardized features are
\begin{equation}
\begin{gathered}
\mu=\frac{1}{C}\sum_{c=1}^{C}h_c,
\qquad
v=\frac{1}{C}\sum_{c=1}^{C}(h_c-\mu)^2,\\
\widehat{h}_c
=
\frac{h_c-\mu}{\sqrt{v+\epsilon}},
\end{gathered}
\label{eq:supp_channel_normalization}
\end{equation}
where $\epsilon>0$ ensures numerical stability.
This normalization reduces the sensitivity of
uncertainty prediction to feature magnitudes.

Combining normalization with the relative-logit
parameterization yields
\begin{equation}
\begin{gathered}
(a_t,s_t)
=
\mathcal{H}_{U}
\bigl(\operatorname{LN}(\mathbf{h}_t)\bigr),\\
\pi_{t,1}=\sigma(a_t),
\qquad
\pi_{t,2}=1-\sigma(a_t),
\qquad
b_t=\exp(s_t).
\end{gathered}
\label{eq:supp_smol_head}
\end{equation}
These parameters are used in the likelihood of
Eq.~\ref{eq:supp_mol_likelihood}.

\noindent \textbf{Implementation.}
We retain the pointwise MLP design of
$\mathcal{H}_{U}$ and reduce its final output
projection to two channels.
In the main model, the head uses a
$128\rightarrow128\rightarrow2$ MLP after LayerNorm.

For compatibility with the existing MoL loss interface,
the predictions are packed into
\begin{equation}
\mathbf{u}_t
=
[a_t/2,\,-a_t/2,\,s_t,\,0].
\label{eq:supp_uncertainty_interface}
\end{equation}
The first two entries recover the mixture weights
through softmax.
The remaining entries correspond to the learned
log-scale $s_t$ and the fixed log-scale zero of
the unit-scale component.
The four-channel interface therefore contains only
two independently predicted quantities.

\noindent \textbf{Optimization discussion.}
The common logit offset $m_t$ does not affect
the likelihood and therefore satisfies
$\partial\ell_t/\partial m_t=0$.
The relative-logit head removes this redundant output,
while input normalization reduces sensitivity
to feature magnitudes.
In the large-model ablation
(Tab.~\ref{tab:mae_ablation}(g)),
LN accounts for most of the accuracy improvement,
while the simplified head provides further gains
on three of the four benchmarks.
Their combination supports the stable optimization
observed in Fig.~\ref{fig:smol}.

\section{Non-Occluded Zero-Shot Results}

Tab.~\ref{tab:comparison_rvc_noc} supplements the all-pixel
results in Tab.~\ref{tab:comparison_rvc} with evaluation
on non-occluded pixels, using the same checkpoints and
inference settings. SGT achieves the best results.

\begin{table}[tbp]
\caption{\textbf{Zero-shot generalization on non-occluded
(Noc) pixels.}
Checkpoints and inference settings follow
Tab.~\ref{tab:comparison_rvc}.
Q and H denote quarter and half resolution, respectively.
EPE is reported in pixels and outlier rates in \%;
lower is better.
The \colorbox{best}{\textbf{best}},
\colorbox{hicell}{second-best}, and
\colorbox{thirdcell}{third-best} results among the listed
methods are highlighted, including ties at the reported precision.}
\label{tab:comparison_rvc_noc}
\centering
\small
\setlength{\tabcolsep}{6pt}

\begin{tabular}{l*{10}{c}}
\toprule
\multirow{2}{*}{Method}
& \multicolumn{2}{c}{KITTI 2012}
& \multicolumn{2}{c}{KITTI 2015}
& \multicolumn{2}{c}{ETH3D}
& \multicolumn{2}{c}{Middlebury (Q)}
& \multicolumn{2}{c}{Middlebury (H)} \\
\cmidrule(lr){2-3}
\cmidrule(lr){4-5}
\cmidrule(lr){6-7}
\cmidrule(lr){8-9}
\cmidrule(lr){10-11}
& EPE & D1
& EPE & D1
& EPE & Bad 1.0
& EPE & Bad 2.0
& EPE & Bad 2.0 \\
\midrule

LAS2-L~\cite{jing2026litestereov2}
& 0.66 & \thirdnum{2.32}
& 0.92 & 3.27
& 0.23 & 1.83
& 0.77 & 5.57
& 2.19 & 7.94 \\

MonSter++~\cite{cheng2025monsterunifiedstereomatching}
& 0.67 & 2.70
& 0.88 & 3.16
& \thirdnum{0.16} & 0.88
& 0.40 & 2.91
& \thirdnum{0.46} & 2.12 \\

BridgeDepth~\cite{guan2025bridgedepth}
& \thirdnum{0.65} & 2.63
& 0.89 & 3.24
& 0.18 & 1.07
& 0.38 & 2.09
& 0.82 & 4.61 \\

PromptStereo~\cite{wang2026promptstereo}
& 0.66 & 2.66
& 0.87 & 3.05
& \second{0.15} & 0.79
& 0.36 & 2.06
& 1.66 & 4.94 \\

FoundationStereo~\cite{wen2025foundationstereozeroshotstereomatching}
& \second{0.62} & \second{2.29}
& \second{0.85} & \bestnum{2.74}
& \bestnum{0.14} & \thirdnum{0.49}
& \bestnum{0.30} & \thirdnum{1.33}
& \bestnum{0.38} & \second{1.15} \\

WAFT-Stereo~\cite{wang2026waft}
& \thirdnum{0.65} & 2.50
& \thirdnum{0.86} & \second{2.84}
& \second{0.15} & \second{0.45}
& \thirdnum{0.33} & \second{1.27}
& 0.49 & \thirdnum{1.47} \\

\midrule
\textbf{SGT (Ours)}
& \bestnum{0.60} & \bestnum{2.28}
& \bestnum{0.84} & \thirdnum{2.86}
& 0.17 & \bestnum{0.43}
& \second{0.31} & \bestnum{1.07}
& \second{0.42} & \bestnum{1.00} \\

\bottomrule
\end{tabular}
\end{table}

\section{Additional Qualitative Results}

\begin{figure}[!htbp]
\centering
\includegraphics[width=\linewidth,height=.40\textheight,keepaspectratio]{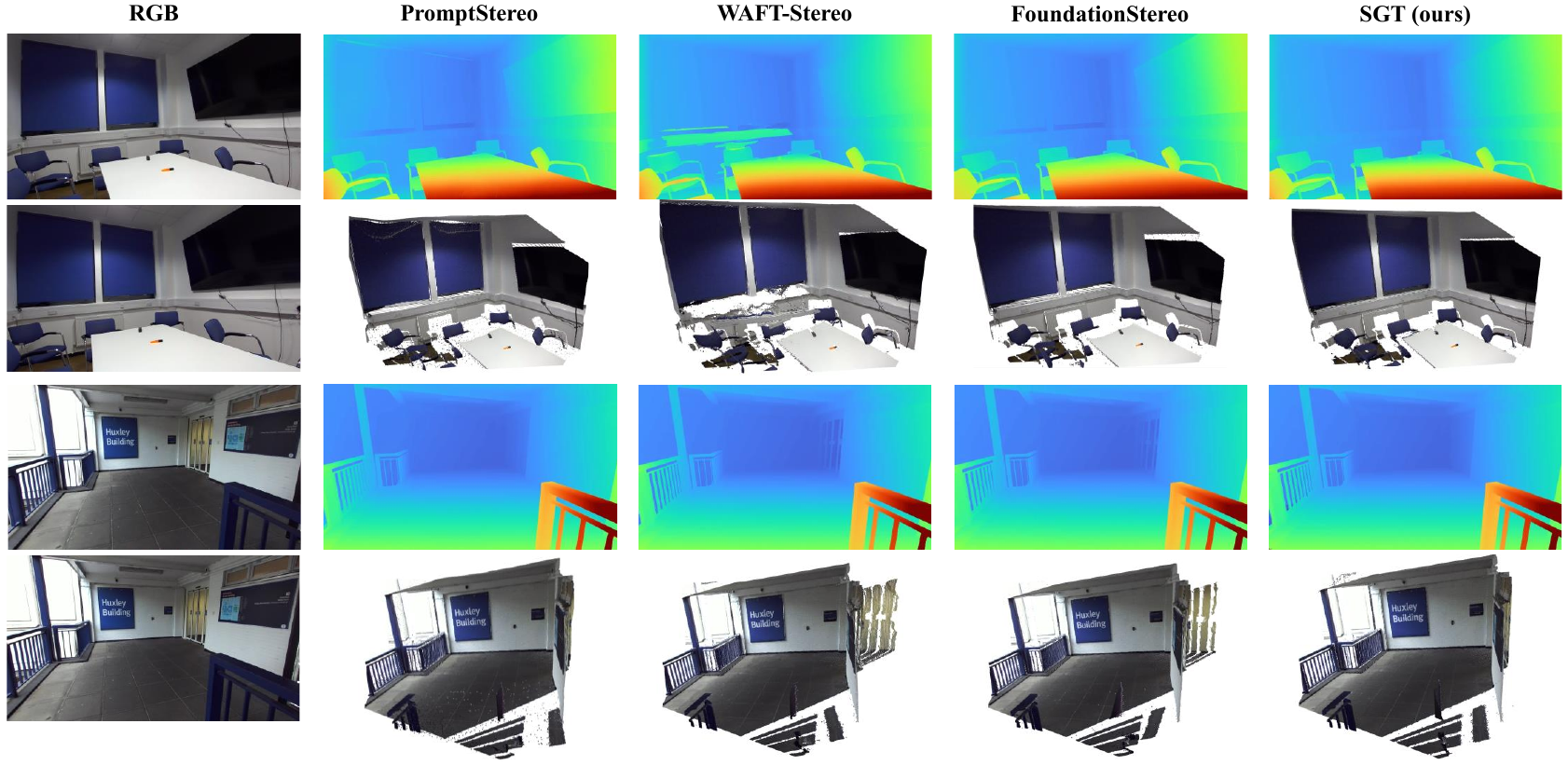}
\caption{{Zero-shot reconstruction of indoor scenes.}
The meeting room and stairwell landing contain weakly
textured surfaces, furniture, and thin railings.
The first column shows the input RGB views.
For each scene, the remaining columns show predicted
disparity maps (top) and reconstructed metric point
clouds (bottom).
SGT preserves object boundaries and coherent planar
structures in both scenes.}
\label{fig:qualitative_indoor}
\end{figure}

\begin{figure}[!htbp]
\centering
\includegraphics[width=\linewidth,height=.40\textheight,keepaspectratio]{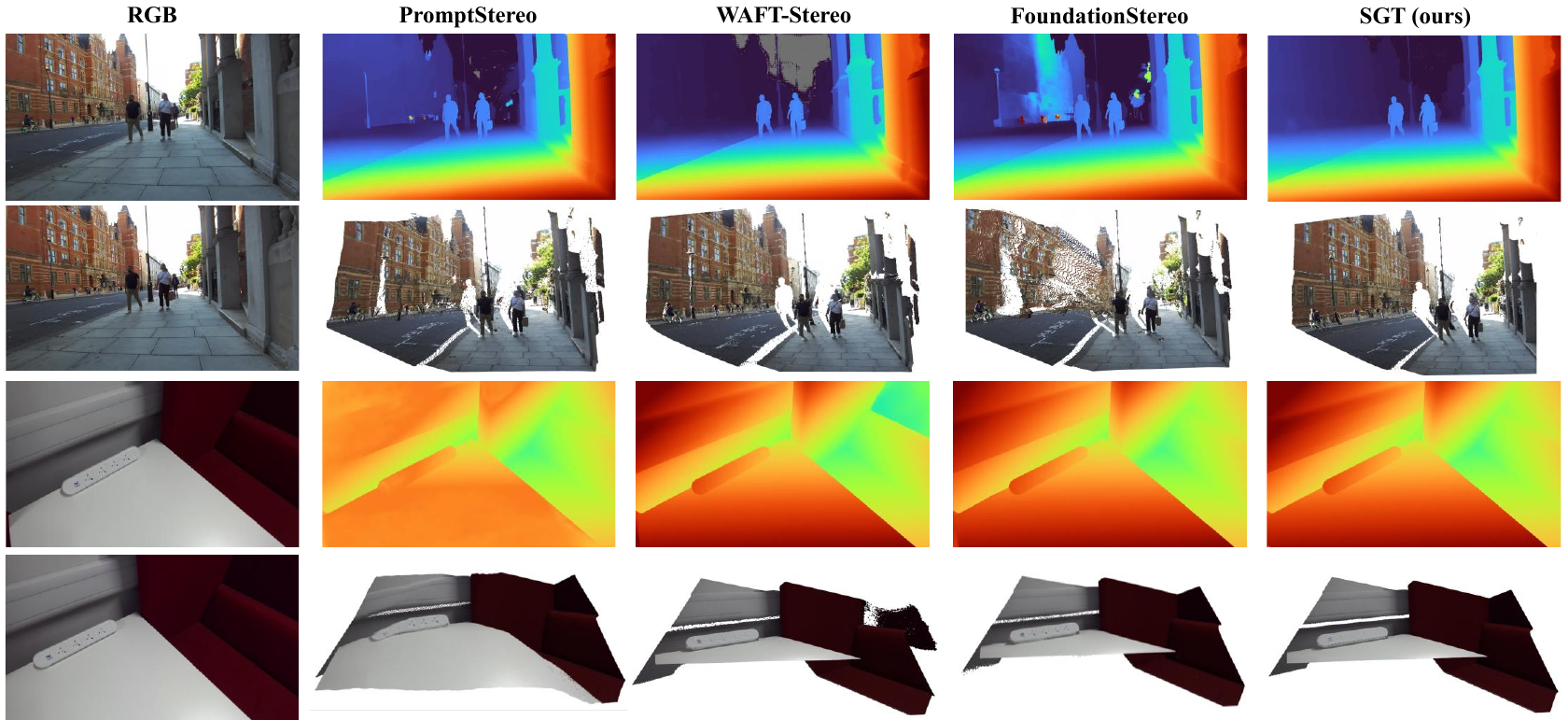}
\caption{{Zero-shot reconstruction of a street scene
and a tabletop scene.}
These examples cover large depth variations outdoors
and shallow surface relief at close range.
The first column shows the input RGB views;
the remaining columns show predicted disparity maps
(top) and reconstructed metric point clouds (bottom)
for each scene.
SGT retains pedestrian silhouettes, scene depth ordering,
and the structure of the tabletop and its small object.}
\label{fig:qualitative_street_tabletop}
\end{figure}

\begin{figure}[!htbp]
\centering
\includegraphics[width=\linewidth,height=.40\textheight,keepaspectratio]{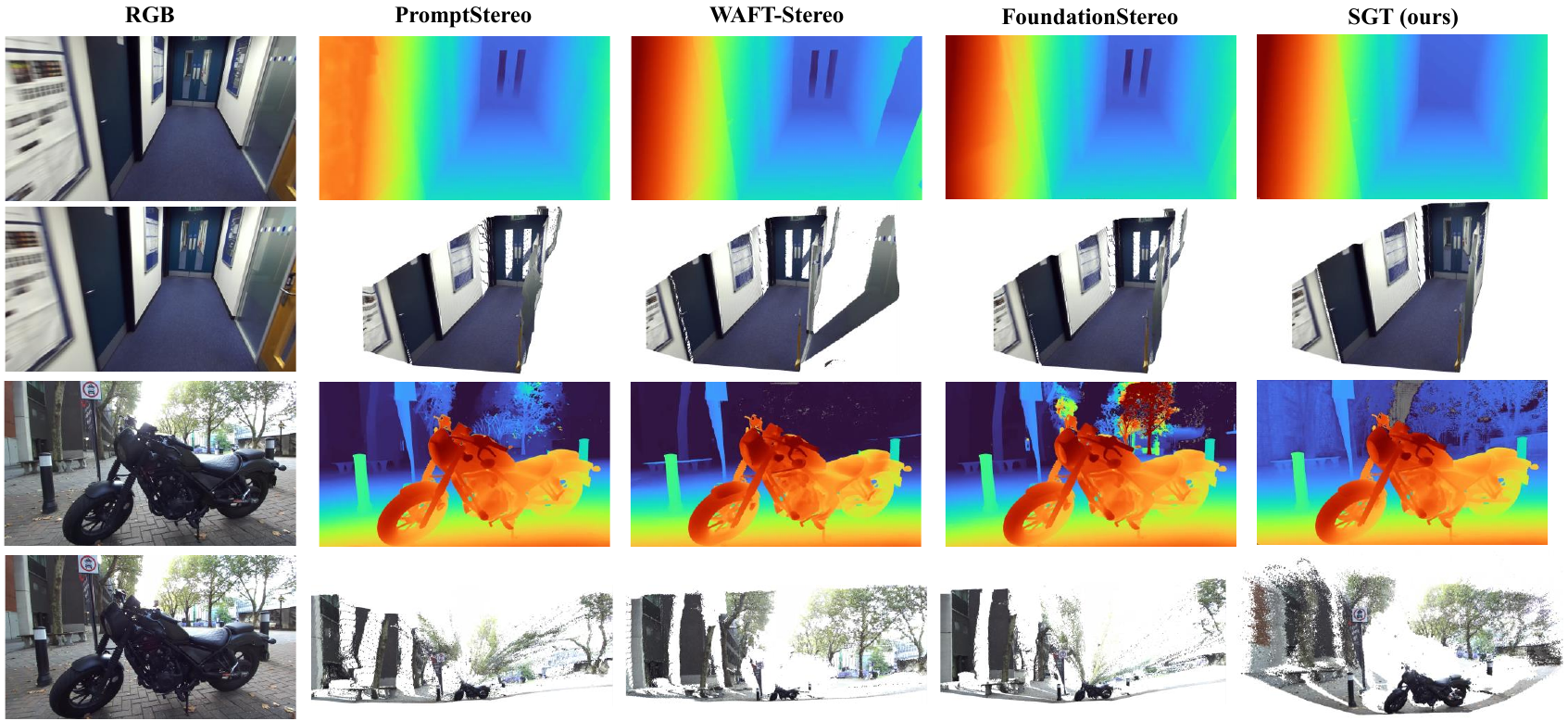}
\caption{{Zero-shot reconstruction in a corridor
and a cluttered outdoor scene.}
The corridor contains repetitive structures and weakly
textured surfaces, while the motorcycle scene includes
overlapping object parts and background vegetation.
The first column shows the input RGB views.
For each scene, predicted disparity maps and reconstructed
metric point clouds are shown in the upper and lower
rows, respectively.
SGT maintains coherent corridor surfaces and clear
foreground--background separation around the motorcycle.}
\label{fig:qualitative_corridor_motorcycle}
\end{figure}

We provide additional zero-shot comparisons on real-world
scenes in
Figs.~\ref{fig:qualitative_indoor},
\ref{fig:qualitative_street_tabletop},
and~\ref{fig:qualitative_corridor_motorcycle}.
Each method uses its checkpoint from
Tab.~\ref{tab:comparison_rvc} without additional fine-tuning.
Alongside disparity maps, we visualize metric point clouds
to examine the reconstructed scene geometry.

Fig.~\ref{fig:qualitative_indoor} shows a meeting room
and a stairwell landing containing large weakly textured
surfaces, furniture, and thin railings.
SGT maintains smooth disparity variation over walls and
table surfaces while retaining boundaries around chairs
and railings.
The point clouds preserve coherent room
layouts, with fewer fragmented structures than some
of the competing reconstructions.

Fig.~\ref{fig:qualitative_street_tabletop} compares an
outdoor street scene with a close-range tabletop scene.
In the street example, SGT retains the pedestrian
silhouettes and the separation between nearby surfaces
and distant buildings.
In the tabletop example, it reconstructs the table,
wall, and chair as distinct surfaces while retaining
the shallow structure of the small tabletop object.

Fig.~\ref{fig:qualitative_corridor_motorcycle} presents
a narrow corridor and an outdoor motorcycle scene.
In the corridor, SGT maintains continuous wall and floor
surfaces without the pronounced surface distortions
visible in some baseline point clouds.
The motorcycle example contains overlapping object parts
and a cluttered vegetation background.
SGT preserves the vehicle outline and its depth separation
from the surrounding scene.

\FloatBarrier
\section{Additional Implementation Details}

\noindent \textbf{Model Parameters.}
Tab.~\ref{tab:parameters} summarizes the parameter
breakdown of SGT.
All parameters are trainable, including the DAv2-L
backbone, which is fully fine-tuned without LoRA.
The refinement updater is shared across all four
iterations, so its parameters are counted once.

\begin{table}[tbp]
\caption{Parameter breakdown of SGT.
Initialization and refinement include their respective
transformers and decoders.
Values are rounded independently.}
\label{tab:parameters}
\centering
\small
\setlength{\tabcolsep}{5pt}
\begin{tabular}{@{}lr@{}}
\toprule
Component & Parameters (M) \\
\midrule
DAv2-L backbone & 304.4 \\
Encoder projections and fusion & 48.7 \\
Initialization (ViT-S + decoder) & 25.8 \\
Refinement (ViT-L + decoder) & 333.7 \\
Input projections and prediction heads & 0.2 \\
\midrule
\textbf{Total} & \textbf{712.7} \\
\bottomrule
\end{tabular}
\end{table}

\noindent \textbf{Training Setup.}
The final SGT model uses a DAv2-L feature encoder
with 128-channel matching features and recurrent states.
We optimize the model using AdamW with weight decay
$10^{-5}$ and an effective global batch size of 64.
The compact ablations in
Tab.~\ref{tab:mae_ablation}(a--f) instead use a global
batch size of 32.
We use a linear one-cycle learning-rate schedule,
with 5\% warm-up when starting a new schedule.
The pretrained feature encoder is fully fine-tuned
with a $0.1\times$ learning-rate multiplier.
Training augmentation includes paired random cropping,
color jitter, random right-image erasing, and
dataset-dependent spatial resizing.
Flipping and vertical jitter are disabled.

\noindent \textbf{Metric Depth Evaluation.}
For stereo methods, predicted disparities are converted
to metric depth using the corresponding camera calibration.
For VGGT and VGGT-$\Omega$, metric scale is recovered
from the known stereo baseline $b$ and predicted camera
centers $\mathbf{C}_L$ and $\mathbf{C}_R$:
\begin{equation}
Z_L =
\frac{b}{\|\mathbf{C}_R-\mathbf{C}_L\|_2}
\widehat{Z}_L,
\end{equation}
where $\widehat{Z}_L$ denotes the predicted left-view depth.
No ground-truth depth is used for scale alignment.
VGGT-$\Omega$ uses the 416-resolution reproduction
checkpoint.

For all methods in Tab.~\ref{tab:metric_depth},
predicted depths are clipped to $[0.001,80]$\,m,
while ground-truth depths remain unchanged.
Metrics are evaluated over all valid ground-truth pixels,
including occluded regions.
We compute metrics for each image and report their
average with equal weight across images.

\section{Computational Cost}

The primary focus of this work is effective model
scaling for full-resolution stereo matching,
with an emphasis on accuracy and generalization.
Inference efficiency was not a primary design objective.
To characterize the computational requirements of
the resulting model, Tab.~\ref{tab:runtime} reports
its inference runtime and GPU memory consumption
alongside FoundationStereo.

Both models are evaluated on a single NVIDIA H200 GPU
with batch size one.
Each configuration uses five warm-up runs followed
by 20 timed runs.
SGT uses BF16 mixed precision, four refinement iterations,
and a maximum disparity of 800 pixels under
PyTorch 2.12.1 and CUDA 13.0.
FoundationStereo uses FP16 mixed precision,
32 refinement iterations, and a maximum disparity
of 416 pixels under PyTorch 2.4.1 and CUDA 12.1.
The measurements therefore describe these specific
inference configurations.

Memory consumption is measured as the peak allocated
GPU memory during inference after warm-up.
It includes resident model weights and inference tensors,
but excludes initialization peaks and CUDA
driver/context overhead.
SGT maintains full-resolution dense features and
recurrent states while repeatedly applying a large
transformer updater.
Reducing the cost of long-sequence attention and
full-resolution refinement, while preserving stereo
accuracy, remains an important direction for future work.

\begin{table}[tbp]
\caption{Inference cost of SGT and
FoundationStereo~\cite{wen2025foundationstereozeroshotstereomatching}
on a single NVIDIA H200 with batch size one.
SGT uses BF16 and FoundationStereo uses FP16.
Time is reported per stereo pair.
Memory denotes peak allocated GPU memory after warm-up,
excluding initialization peaks and CUDA context overhead.}
\label{tab:runtime}
\centering
\small
\setlength{\tabcolsep}{4pt}
\begin{tabular}{@{}l*{4}{w{c}{32pt}}@{}}
\toprule
\multirow{3}{*}{Resolution}
& \multicolumn{2}{c}{SGT}
& \multicolumn{2}{c}{FoundationStereo} \\
\cmidrule(lr){2-3}
\cmidrule(lr){4-5}
& Time & Memory & Time & Memory \\
& (s) & (GiB) & (s) & (GiB) \\
\midrule
$640\times480$
& 0.24 & 4.98 & 0.22 & 2.78 \\
$1280\times720$
& 0.87 & 9.56 & 0.52 & 5.51 \\
$1920\times1080$
& 2.85 & 18.26 & 1.00 & 10.44 \\
\bottomrule
\end{tabular}
\end{table}

\end{document}